\documentclass[twocolumn,3p,times,authoryear]{elsarticle}
\makeatletter
\renewcommand\paragraph{\@startsection{paragraph}{4}{\z@}%
  {1.5ex \@plus .5ex \@minus .2ex}{-1em}{\normalfont\normalsize\bfseries}}
\makeatother

\usepackage[switch]{lineno}
\usepackage[utf8]{inputenc}
\usepackage[T1]{fontenc}
\usepackage{amsmath,amssymb,amsthm,mathtools,bm}
\usepackage{graphicx}
\usepackage{booktabs,multirow,array}
\usepackage{adjustbox}
\usepackage[ruled,vlined,linesnumbered]{algorithm2e}
\usepackage{xcolor}
\usepackage{enumitem}
\usepackage{hyperref}
\usepackage{url}
\usepackage{xurl}
\usepackage{cleveref}
\hypersetup{
  pdftitle={Phased Norm-Gated Weight Decay for Faster Grokking},
  pdfauthor={Hoang-Thang Ta},
  pdfkeywords={Grokking, Weight decay, Weight norm, Generalization, Training dynamics}
}

\crefname{appendix}{Appendix}{Appendices}\Crefname{appendix}{Appendix}{Appendices}
\crefname{equation}{Eq.}{Eqs.}\Crefname{equation}{Eq.}{Eqs.}
\crefname{algocf}{Algorithm}{Algorithms}\Crefname{algocf}{Algorithm}{Algorithms}
\crefname{proposition}{Proposition}{Propositions}\Crefname{proposition}{Proposition}{Propositions}

\setlist{noitemsep, topsep=0pt, partopsep=0pt, parsep=0pt, left=15pt}

\theoremstyle{definition}
\newtheorem{proposition}{Proposition}
\renewenvironment{proof}{\par\noindent\textbf{Proof.}\ }{\hfill$\square$\par\medskip}

\newcommand{\pngwd}{\texorpdfstring{PNG-WD}{PNG-WD}}
\newcommand{\lnorm}{\lambda_{\mathrm{norm}}}

\SetCommentSty{mycommfont}
\SetArgSty{textup}

\journal{Neural Networks}

\begin{document}

\begin{frontmatter}

\title{Phased Norm-Gated Weight Decay for Faster Grokking}

\author[aff1,aff2]{Hoang-Thang Ta\corref{cor1}}
\ead{thangth@uit.edu.vn}
\cortext[cor1]{Corresponding author.}

\address[aff1]{University of Information Technology, Ho Chi Minh City, Vietnam}% TODO: add full postal address
\address[aff2]{Vietnam National University Ho Chi Minh City, Ho Chi Minh City, Vietnam}

\begin{abstract}
Grokking is the delayed jump from memorization to generalization on small datasets trained for many steps. On the standard benchmarks, we show that one of two factors dominates the delay. With a standard initialization, the timing of weight decay matters most: decay applied before memorization can prevent it, and decay that stays weak afterwards keeps the model in the memorizing solution. With an enlarged initialization, the main factor is an excess weight norm that weight decay removes only slowly. We propose Phased Norm-Gated Weight Decay (\pngwd{}). It raises weight decay at a memorization step detected online from the training accuracy or loss. It also shrinks the weights with a norm gate that acts only on an excess norm and switches itself off otherwise. On modular multiplication, MNIST, QM9 and sparse parity, against eleven baselines, \pngwd{} reaches the threshold on all 30 runs and never ranks below third. Every method that is faster on one task fails or becomes much slower on another. On modular multiplication it is the fastest method, about twice as fast as Grokfast-EMA. Without the phases, modular multiplication and sparse parity fall back to the slow baseline, and without the gate, MNIST and QM9 do. An optional rule that sets the decay from the training loss reaches the threshold from start values spread over a factor of 16. For every method we analyze, the gradient concentrates on few weights at the same time as the model generalizes, not earlier, so it gives no advance warning. Code is available at \url{https://github.com/hoangthangta/PNG-WD-Grokking}.
\end{abstract}

%% Highlights: Neural Networks asks for a separate file (highlights.txt); kept here for reference.
%\begin{highlights}
%\item Grokking delay is dominated by weight decay timing or by an excess initial norm.
%\item PNG-WD raises weight decay at a memorization step detected online.
%\item A one-sided norm gate removes excess norm and switches off when not needed.
%\item PNG-WD groks on every seed of four tasks and never ranks below third.
%\item Gradient concentration coincides with generalization but does not predict it.
%\end{highlights}


\end{frontmatter}

% =============================================================================================
\section{Introduction}
% =============================================================================================
\begin{figure*}[!tp]
  \centering
  \includegraphics[width=\linewidth]{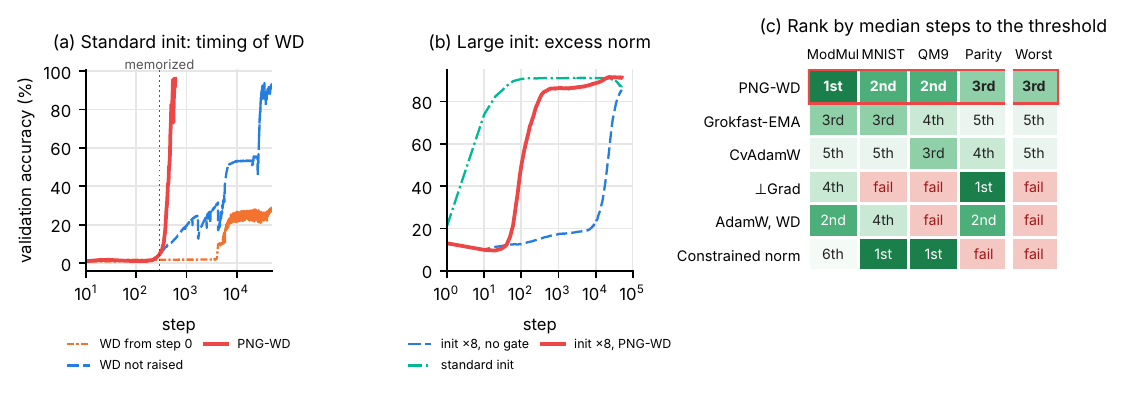}
  \caption{Two factors behind delayed generalization and how \pngwd{} compares across tasks. (a) Modular multiplication (ModMul) from a standard initialization: weight decay (WD) applied from the first step prevents memorization, and a decay that is not raised after memorization (dashed line) leaves the model at low accuracy for thousands of steps; \pngwd{} raises the decay at this point. (b) MNIST from an eight times larger initialization: the norm gate of \pngwd{} removes the excess norm and brings the model close to a standard initialization. Curves: median over seeds. (c) Rank of each method on each task by median steps to the threshold; ``fail'': fewer than half of the seeds reach the threshold. Worst: lowest rank over the four tasks. Ranks are among the six methods shown; the standard-initialization oracle is not ranked. \pngwd{} is the fastest on ModMul, never fails and has the best worst-case rank.}
  \label{fig:teaser}
\end{figure*}

Grokking is a training phenomenon in which a model first fits its training set perfectly while its validation performance stays at chance level. Only much later, often after tens or hundreds of thousands of steps, does the model generalize abruptly \citep{power2022grokking}. It was first reported on small algorithmic datasets, such as modular arithmetic, and later reproduced on MNIST, QM9 and IMDb by training from an enlarged initialization \citep{liu2023omnigrok}. Grokking is studied to understand how neural networks generalize \citep{liu2022towards,nanda2023progress,varma2023circuit,kumar2024lazyrich}, but the delay is also a practical problem: the model needs far more steps to generalize than to fit the training data.

Several methods shorten this delay. Grokfast amplifies the slow component of the gradient with a moving-average or exponential-moving-average filter \citep{lee2024grokfast}. Constrained-norm training fixes the weight norm to a chosen value \citep{liu2023omnigrok}. $\perp$Grad removes the gradient component parallel to the weights to avoid softmax collapse \citep{prieto2025grokking}. Adaptive weight decay methods change the decay strength from training signals \citep{franke2024cpr,pandev2026cvadamw}, and critical-window methods apply weight decay only in a chosen interval of training \citep{ali2026critical}. In our experiments, each of them breaks down on at least one of four standard grokking benchmarks.

On the standard benchmarks, the delay has two main sources. On algorithmic tasks trained from a standard initialization (modular multiplication, sparse parity), the model memorizes within a few hundred steps, and the delay is set by the weight decay that acts after memorization. On modular multiplication, weight decay from the first step prevents memorization altogether, and weak weight decay after memorization keeps the model in the memorizing solution. On MNIST and QM9, grokking is induced by multiplying the initial weights by 8 and 3, respectively \citep{liu2023omnigrok}. Here the delay is the time weight decay needs to remove the excess norm, and a model trained from the standard initialization generalizes within 30 steps on MNIST. A method that handles only one of them cannot be fast on both kinds of task.

We propose Phased Norm-Gated Weight Decay (\pngwd{}), which handles both factors with three components. An online memorization step $s_1$ is detected during training from the running training accuracy (or loss, for regression), without an extra evaluation pass. A phased weight decay keeps the decay low until $s_1$ (Warm-up) and raises it afterwards (Comprehension). A norm gate shrinks the weights only while their norm exceeds that of a standard initialization, and switches itself off when the initial norm is not larger. Two optional extensions set the Comprehension decay from the training loss and keep long training stable after generalization (Stabilization).

Our contributions are:
\begin{itemize}
    \item \textbf{A diagnosis of delayed generalization:} on the standard grokking benchmarks, we show that the delay is dominated either by the timing of weight decay (standard initialization) or by an excess initial norm (enlarged initialization). Ablations and an initialization sweep show which factor acts on which task (\Cref{fig:teaser}a,b).
    \item \textbf{\pngwd{}, a weight decay rule that follows this diagnosis:} it raises the decay at an online memorization step and removes an excess norm with a one-sided gate. The gate switches itself off when the initialization is standard, so the same settings serve both kinds of task. It costs one norm computation per step, and its two optional extensions reduce the tuning of the Comprehension decay and keep long training stable.
    \item \textbf{A common evaluation of grokking acceleration:} eleven baselines on four tasks, 5 to 10 seeds, one evaluation grid and censoring-aware statistics. Under this protocol, every other method is slow or fails on at least one task. \pngwd{} reaches the threshold on all 30 runs, is the fastest method on modular multiplication and is among the three fastest methods on every task (\Cref{fig:teaser}c).
    \item \textbf{An analysis of gradient inequality across methods:} memorization is a plateau of low inequality, and generalization coincides with a concentration of the gradient on few weights for every method we analyze. This concentration does not announce generalization in advance. \pngwd{} reaches the same state earlier.
\end{itemize}

The rest of the paper is organized as follows. \Cref{sec:related} reviews related work, \Cref{sec:causes} identifies the two factors and \Cref{sec:method} describes \pngwd{}. \Cref{sec:setup,sec:results} give the setup and the main comparison, \Cref{sec:ablation} the ablations and further experiments, and \Cref{sec:dynamics} the training dynamics. \Cref{sec:discussion,sec:conclusion} discuss the limitations and conclude.

% =============================================================================================
\section{Related Work}\label{sec:related}
% =============================================================================================
\subsection{Understanding grokking}
\citet{power2022grokking} reported grokking on algorithmic datasets and observed that weight decay strongly reduces the delay. \citet{liu2022towards} explained it as the slow formation of structured representations, and \citet{nanda2023progress} traced the Fourier circuit learned for modular addition. \citet{varma2023circuit} described grokking as a competition between a memorizing and a generalizing circuit, in which weight decay favors the more efficient generalizing one; \citet{merrill2023tale} found a similar competition on sparse parity. \citet{lyu2024dichotomy} proved that a large initialization with a small weight decay can produce grokking, and \citet{kumar2024lazyrich} linked it to the transition from lazy to rich training dynamics. \citet{liu2023omnigrok} showed that generalizing solutions lie in a narrow range of weight norms and induced grokking on MNIST, QM9 and IMDb by enlarging the initialization. \citet{barak2022hidden} found that on sparse parity the gradient carries a hidden progress signal long before the loss improves.

\subsection{Accelerating grokking}
Grokfast \citep{lee2024grokfast} amplifies the low-frequency part of the gradient with a moving-average (MA) or exponential-moving-average (EMA) filter but keeps a fixed weight decay, so it does not separate memorization from generalization. Constrained-norm training \citep{liu2023omnigrok} projects the weights onto a fixed norm after each step, and Constrained Parameter Regularization (CPR) \citep{franke2024cpr} bounds a per-matrix norm statistic. Both help when the initialization is too large but slow learning when it is not. \citet{prieto2025grokking} attribute part of the delay to softmax collapse and propose StableMax and $\perp$Grad, which removes the gradient component along the weights but does not reduce an excess norm. Critical-window methods \citep{ali2026critical} apply weight decay only in a fixed interval of training. CvAdamW \citep{pandev2026cvadamw} is the closest to our phases: it raises the weight decay once a training-accuracy gate signals memorization, but its decay follows a logit statistic and it has no term for an excess norm.

\subsection{Timing of regularization}
Weight decay is a classical regularizer \citep{krogh1992simple}, and its effect depends on the optimizer and the architecture \citep{zhang2019three,loshchilov2019decoupled}. \citet{golatkar2019time} showed that weight decay mainly matters early in training on standard image tasks, and that removing it later has little effect. \citet{xie2023overlooked} showed that weight decay can cause large gradient norms late in training and proposed scheduling it. These results concern standard training without grokking, where the useful period of regularization is early. On algorithmic grokking tasks the opposite holds: weight decay before memorization can be harmful (\Cref{sec:causes}), and it matters after memorization. The step that separates the two periods also varies across tasks and seeds (from about 90 steps on parity to about 800 on MNIST in our runs), so a schedule fixed in steps cannot place it reliably.

\subsection{Research gap and our position}
Prior work explains grokking either through regularization or through the weight norm, and each acceleration method is built on one of these views. To our knowledge, no prior work separates the two factors, measures which one dominates on each standard benchmark, or designs a rule that handles both. In practice, every method that targets one factor is slow or fails on the tasks where the other factor dominates.

Two further gaps concern timing and evaluation. Most methods that change regularization over time use fixed steps or windows, although the memorization step can be observed during training and differs between tasks and seeds. Comparisons are also often made on one or two tasks with few seeds and no common evaluation grid, which hides failures on other regimes. \Cref{tab:related} in \ref{app:baselines} summarizes the differences.

\subsection{Novelty of \pngwd{}}
The main novelty of this work is the diagnosis of two separable factors and a rule built on it (\Cref{sec:causes,sec:initscale}). Earlier analyses describe one mechanism. \citet{liu2023omnigrok} explain grokking by the weight norm and induce it with an enlarged initialization. They do not, however, separate an excess present at initialization, which can be removed before memorization, from the decay needed after memorization, and they give no training rule that handles both.

Two parts of the rule build on earlier methods, with changes that matter for the results. Constrained-norm training also controls the norm, but it holds it fixed in both directions and is the limit of a gate of infinite strength (\Cref{prop:equilibrium}). The norm gate only pulls the norm down while it is above that of a standard initialization, so the optimizer can still raise it when the loss needs it. The gate also turns itself off when the initial norm is not too large. CvAdamW also opens its decay at a 99\% training-accuracy gate, but its decay strength follows a statistic of the attention logits and it was tested on modular addition only. In \pngwd{}, the memorization step only decides when the decay rises. The ablations show that both the phases and the gate are needed (\Cref{sec:ablation}).

% =============================================================================================
\section{Two Factors Behind Delayed Generalization}\label{sec:causes}
% =============================================================================================
We use four tasks (\Cref{sec:setup}). Two are trained from a standard initialization (modular multiplication, ModMul, and sparse parity) and two from an enlarged initialization (MNIST with weights multiplied by 8 and QM9 with weights multiplied by 3, following \citet{liu2023omnigrok}). Three observations from our runs motivate the method.

On ModMul, the model reaches 99\% training accuracy at a median of 291 steps. Applying the Comprehension weight decay from step 0 instead of from $s_1$ prevents grokking on all 5 seeds within 50,000 steps. On sparse parity, the same change has no effect, so the Warm-up phase is not always needed but does no harm (\Cref{tab:ablation}). If instead the decay is not raised after $s_1$, it stays at its Warm-up value of 0. ModMul then groks only after about 35,000 steps on 4 of 5 seeds, the same as training without weight decay.

On MNIST, a model trained from the standard initialization reaches the threshold in 30 steps, against 45,950 steps from the 8 times larger initialization (\Cref{tab:mnist}). On QM9, the standard initialization reaches the loss threshold at a median of 290 steps, against no seed within 50,000 steps. A fixed weight decay shrinks the weights by a factor of about $1 - \eta\lambda$ per step. For the decays that train well this is slow, and a decay large enough to remove the excess quickly keeps acting after the excess is gone.

The observations on ModMul call for a weight decay that changes at the memorization step, and those on MNIST and QM9 for a term that removes an excess norm quickly and stops once the norm is back to normal. \pngwd{} combines both.

% =============================================================================================
\section{Phased Norm-Gated Weight Decay}\label{sec:method}
% =============================================================================================
\begin{figure*}[!tp]
  \centering
  \includegraphics[width=0.85\linewidth]{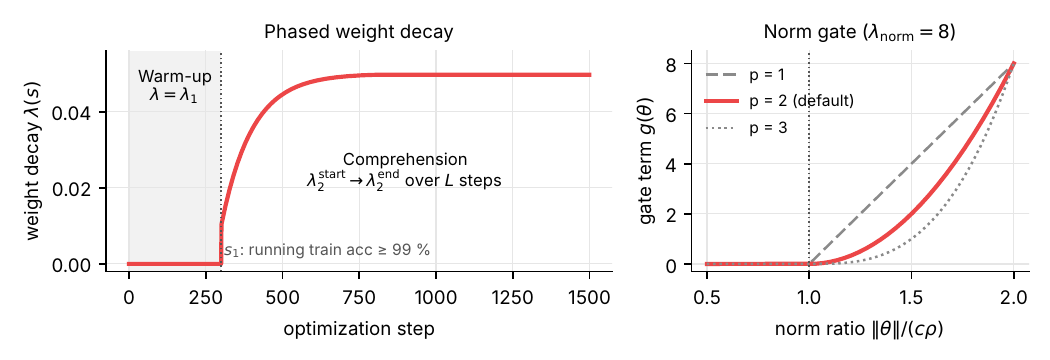}
  \caption{The two mechanisms of \pngwd{}, the phased weight decay (switched at the memorization step) and the norm gate. Left: weight decay over training. The decay is $\lambda_1$ until the memorization step $s_1$ and then rises from $\lambda_2^{\mathrm{start}}$ to $\lambda_2^{\mathrm{end}}$ with the exponential schedule of \Cref{eq:exp}. Right: the norm-gate term $g(\theta)$ of \Cref{eq:gate} as a function of the norm ratio for three powers $p$. The term is zero while the norm is at most $c\rho$.}
  \label{fig:method}
\end{figure*}

Let $\theta_s$ denote all trainable weights at step $s$, $\eta_s$ the learning rate, $T$ the step budget and $\|\cdot\|$ the Euclidean norm over all weights. \pngwd{} wraps a standard optimizer (Adam or AdamW) and, before each optimizer step, (i) updates the online memorization detector, (ii) sets the weight decay of the current phase and (iii) applies the norm gate (\Cref{fig:method}). It adds no gradient filter and stores no per-parameter state. The automatic Comprehension decay and the Stabilization phase at the end of this section are optional; all main results use the core method without them.

\subsection{Online memorization step}\label{sec:s1}
Let $a_s$ be the training accuracy of the mini-batch at step $s$. We keep a running average $\bar a_s = \beta\,\bar a_{s-1} + (1 - \beta)\,a_s$ with $\beta = 0.9$ and define
\begin{equation}
  s_1 = \min\{\, s \ge s_{\min} : \bar a_s \ge \tau_{\mathrm{acc}} \,\}, \qquad \tau_{\mathrm{acc}} = 99\%.
  \label{eq:s1}
\end{equation}
For regression we use the running training loss $\bar\ell_s$ and the condition $\bar\ell_s \le (1 - R^2_{\min})\,\mathrm{Var}(y_{\mathrm{train}})$ with $R^2_{\min} = 0.99$, that is, the model explains 99\% of the variance of the training targets. The lower bound $s_{\min}$ is 0 by default, and the detector uses only quantities the training loop already computes. Until $s_1$ is detected, the model is in Warm-up. CvAdamW \citep{pandev2026cvadamw} uses a similar 99\% training-accuracy gate, checked once per epoch; here the gate uses a running average so that it works with mini-batches, sets the phases and is extended to regression.

The running average keeps a single favorable mini-batch from triggering $s_1$. Its window of about $1/(1 - \beta) = 10$ batches is short compared with the time the model needs to memorize, and with full-batch training the average has no effect. The choice of $\beta$ and $\tau_{\mathrm{acc}}$ is examined in \Cref{sec:sensitivity}.

\subsection{Phased weight decay}\label{sec:phases}
The weight decay at step $s$ is
\begin{equation}
  \lambda(s) =
  \begin{cases}
    \lambda_1, & s \le s_1,\\
    \lambda_2^{\mathrm{start}} + \Delta\lambda_2\,\varphi(r_s), & s > s_1,
  \end{cases}
  \label{eq:phases}
\end{equation}
where $\Delta\lambda_2 = \lambda_2^{\mathrm{end}} - \lambda_2^{\mathrm{start}}$, $r_s = \min((s - s_1)/L,\, 1)$, and $\varphi$ is the saturating exponential shape
\begin{equation}
  \varphi(r) = 1 - \exp(-5r), \qquad r \in [0, 1].
  \label{eq:exp}
\end{equation}
The first case is the Warm-up phase and the second the Comprehension phase. The Warm-up decay is low so that it does not prevent memorization. After $s_1$ the decay must become strong soon, because a weak decay leaves the model in the memorizing solution. The exponential shape puts most of the increase early (63\% at $r = 0.2$) but avoids a discontinuous jump in the update. A constant Comprehension decay is the special case $\lambda_2^{\mathrm{start}} = \lambda_2^{\mathrm{end}}$. The decay is applied in the way the base optimizer expects: as a coupled L2 term added to the gradient for Adam and as decoupled weight decay for AdamW \citep{loshchilov2019decoupled}.

\subsection{Norm gate}\label{sec:gate}

The gate compares the current weight norm $\|\theta\|$, the L2 norm of all trainable parameters including biases and embeddings, with a reference norm $\rho$, the norm the same network would have under its standard initialization. When the initialization is multiplied by a known scale $\alpha$ (8 for MNIST and 3 for QM9), $\rho = \|\theta_0\| / \alpha$, where $\theta_0$ are the initial weights. When the scale is unknown, $\rho$ is the norm of a freshly initialized copy of the network (both choices are compared in \Cref{tab:ablation_extra}). In each step $s$, the gradient is computed first. The gate then shrinks the weights, and the optimizer updates the shrunk weights using that same gradient, without computing it again:
\begin{equation}
  \begin{aligned}
  \theta_s &\leftarrow \theta_s \max\!\big(0,\, 1 - \eta_s\, g(\theta_s)\big),\\
  g(\theta) &= \lnorm \, \max\!\left(0, \frac{\|\theta\|}{c\,\rho} - 1\right)^{p},
  \end{aligned}
  \label{eq:gate}
\end{equation}
where $\eta_s$ is the learning rate at step $s$, $\lnorm$ is the gate strength, $c$ scales the reference norm ($c > 1$ lets the norm settle slightly above $\rho$) and $p$ is the power of the gate. Unless stated otherwise, $\lnorm = 8$, $p = 2$ and $c = 1$ on all tasks. The gate is zero whenever $\|\theta\| \le c\rho$. Unlike constrained-norm training, it therefore never holds the norm at a fixed value, and the optimizer can still raise the norm when the loss requires it. The power $p$ sets how fast the gate grows with the excess: with $p = 2$ it removes a large excess quickly but is weak near $c\rho$, so it does not pin the norm there; $p = 1$ removes a large excess more slowly, and $p = 3$ can make $\eta_s\, g(\theta)$ exceed 1 and set all weights to zero in one step. \ref{app:theory} gives the condition under which the gate brings the norm down to $c\rho$ without overshooting. The gate does not depend on the phase and acts from the first step.

\subsubsection{Self-disabling}
If $\|\theta_0\| \le 1.01\,\rho$ at the start of training, the gate is switched off for the whole run. With a standard initialization, \pngwd{} therefore reduces to phased weight decay, and with an enlarged initialization the gate is active. The same configuration can thus be used without knowing in advance which factor delays generalization.

\subsection{Algorithm and cost}
\Cref{alg:pngwd} summarizes one training step. Compared with the base optimizer, \pngwd{} computes one global weight norm per step and multiplies the decayed weights by one scalar. It keeps no copy of the gradients, unlike Grokfast-MA (a window of past gradients) or Grokfast-EMA (one EMA buffer per weight). This extra work is small compared with the forward and backward passes.

\begin{algorithm*}[!th]
\caption{One training step of \pngwd{}}\label{alg:pngwd}
\KwIn{step $s$, batch $(x, y)$, weights $\theta$, base optimizer (Adam or AdamW), learning rate $\eta_s$; settings $\beta, \lambda_1, \lambda_2^{\mathrm{start}}, \lambda_2^{\mathrm{end}}, L, \tau_{\mathrm{acc}}, \lnorm, p, c$; reference norm $\rho$; gate switch \texttt{gate\_on}}
compute loss $\ell$ and batch accuracy $a$ on $(x, y)$; compute gradients $\nabla_\theta \ell$\;
\If(\tcp*[f]{online memorization step}){$s_1$ not yet set}{
    $\bar a \leftarrow \beta\,\bar a + (1 - \beta)\,a$\;
    \lIf{$\bar a \ge \tau_{\mathrm{acc}}$ and $s \ge s_{\min}$}{$s_1 \leftarrow s$}
}
\eIf(\tcp*[f]{phased weight decay}){$s_1$ not set or $s \le s_1$}{
    $\lambda \leftarrow \lambda_1$\;
}{
    $\lambda \leftarrow \lambda_2^{\mathrm{start}} + (\lambda_2^{\mathrm{end}} - \lambda_2^{\mathrm{start}})\,\big(1 - \exp(-5 \min((s - s_1)/L,\, 1))\big)$\;
}
\If(\tcp*[f]{norm gate}){\texttt{gate\_on}}{
    $g \leftarrow \lnorm \max(0, \|\theta\| / (c\rho) - 1)^p$\;
    $\theta \leftarrow \theta \cdot \max(0, 1 - \eta_s g)$\;
}
set the weight decay of the optimizer to $\lambda$ (AdamW), or add $\lambda\theta$ to $\nabla_\theta \ell$ (Adam)\;
optimizer step\;
\end{algorithm*}

\subsection{Automatic Comprehension decay}
The Comprehension decay $\lambda_2$ has to be strong enough to pull the model away from the memorizing solution but not so strong that it prevents generalization. As an option, \pngwd{} finds it during training. At $s_1$ the decay starts from a value $\lambda_2^{\mathrm{start}}$ and is multiplied by 1.2 every 50 steps. When the running training loss (smoothed as in \Cref{eq:s1}) exceeds twice its lowest value since $s_1$, the decay has become strong enough to move the model off the memorizing solution. It is held constant from then on. The rule uses only the training loss, and the decay never exceeds 100 times its start value. \Cref{sec:autowd} evaluates the rule from several start values.

\subsection{Stabilization phase}
Two phases are enough to reach generalization. A strong Comprehension decay, however, keeps shrinking the weights after the model generalizes, and over long training it can drive them to a solution too small to represent the task. For training that continues after generalization, \pngwd{} has an optional third phase (Stabilization) that starts at a second step $s_2$ and lowers the learning rate by a factor of 10. This slows the shrinkage by the same factor. $s_2$ is the first step at which the validation metric reaches a chosen level on two consecutive evaluations; \Cref{sec:phase3} gives the values used and examines when this phase is needed.

% =============================================================================================
\section{Experimental Setup}\label{sec:setup}
% =============================================================================================
\subsection{Tasks}
We use four standard grokking tasks, which fall into two groups that match the two factors of \Cref{sec:causes}. On modular multiplication (ModMul) and sparse parity, grokking appears without any change to the model: a small training set and long training are enough, and the model memorizes long before it generalizes \citep{power2022grokking,barak2022hidden}. On MNIST and QM9, standard training generalizes almost at once, so \citet{liu2023omnigrok} induced grokking by training on a small subset and multiplying all initial weights by a constant, 8 for MNIST and 3 for QM9. In this paper, a standard initialization is the default PyTorch initialization of each layer, and an enlarged initialization is the same initialization multiplied by this constant.

Each task learns a map $f_\theta: x \mapsto y$. In ModMul, $x = (a, \times, b, =)$ is a token sequence with $a \in \{0, \dots, 96\}$ and $b \in \{1, \dots, 96\}$, and $y = ab \bmod 97$ is one of 97 classes. In MNIST, $x \in [0, 1]^{784}$ is a flattened $28 \times 28$ image and $y \in \{0, \dots, 9\}$ is its digit, encoded as a one-hot vector. In QM9, $x = (\mathcal{V}, \mathcal{E})$ is a molecular graph with atom features in $\mathbb{R}^{11}$ and bond features, and $y \in \mathbb{R}$ is its isotropic polarizability. In sparse parity, $x \in \{0, 1\}^{n}$ is a bit string with $n = 43$, and $y = (x_1 + \dots + x_k) \bmod 2$ is the parity of its first $k = 3$ bits. \Cref{tab:tasks} lists the four tasks, their seeds and budgets, and the validation threshold that defines ``grokked''.

\begin{table*}[!tp]
\caption{Tasks, budgets and reported metrics. Init: multiplier of the standard initialization. Threshold: the validation level that defines ``grokked''. The MNIST threshold follows the relative criterion of Grokfast, 95\% of the final validation accuracy of the baseline; with our baseline (88.84\%, mean of 5 seeds) this gives 84.40\%.}
\label{tab:tasks}
\centering
\small
\begin{adjustbox}{max width=\linewidth}
\begin{tabular}{lllllll}
\toprule
\textbf{Task} & \textbf{Model} & \textbf{Init} & \textbf{Seeds} & \textbf{Budget} & \textbf{Threshold} & \textbf{Main metrics} \\
\midrule
ModMul & Transformer & $\times 1$ & 5 & 50k & val acc $\ge 95\%$ & steps to threshold \\
MNIST & MLP & $\times 8$ & 5 & 50k (baseline 100k) & val acc $\ge 84.40\%$ & steps, final val acc \\
QM9 & NNConv & $\times 3$ & 10 & 50k & val loss $\le 1.0$ & min val loss, steps \\
Sparse parity & MLP & $\times 1$ & 10 & 50k & val acc $\ge 95\%$ & steps to threshold \\
\bottomrule
\end{tabular}
\end{adjustbox}
\end{table*}

\subsection{Datasets and models}
The datasets and models are those of the original works, unchanged. ModMul, MNIST and QM9 follow the Grokfast code and settings \citep{lee2024grokfast}, which in turn follow \citet{power2022grokking} and \citet{liu2023omnigrok}. Sparse parity follows \citet{barak2022hidden} and \citet{prieto2025grokking}.

\begin{itemize}
    \item ModMul: all $97 \times 96 = 9{,}312$ pairs $(a, b)$, split 50/50 into training and validation sets. The answer is read at the last position of the sequence. Model: 2-layer decoder-only Transformer \citep{vaswani2017attention} (width 128, 4 heads, 422,656 parameters), cross-entropy loss, Adam with learning rate $10^{-3}$, $(\beta_1, \beta_2) = (0.9, 0.98)$, batch 512 and a 10-step learning-rate warm-up.
    \item MNIST \citep{lecun1998gradient}: the first 1,000 training images, evaluated on the 10,000 test images. Model: MLP 784-200-200-10 with ReLU, MSE loss on the one-hot targets, AdamW with learning rate $10^{-3}$, weight decay 0.01 and batch 200.
    \item QM9 \citep{ramakrishnan2014qm9}: the first 100 molecules, split 50/50. Model: two NNConv graph convolutions \citep{gilmer2017neural} (11 to 32 to 16 features), sum pooling and an MLP 16-32-1, MSE loss, AdamW with learning rate $10^{-3}$, no weight decay and batch 32.
    \item Sparse parity: 2,000 distinct bit strings, split 50/50. Model: MLP with two hidden layers of 200 units, cross-entropy loss, AdamW with learning rate $10^{-3}$, $\beta_2 = 0.98$ and full batch.
\end{itemize}

\subsection{Baselines}
All baselines use the same data, model, optimizer, budget and seeds as \pngwd{}. Their hyperparameters follow the Grokfast scripts or the original papers (Appendix~\ref{app:hparams}).
\begin{itemize}
    \item Baseline: the base optimizer with the weight decay of the original script.
    \item AdamW, WD: AdamW with a constant, larger weight decay (1.0 on ModMul and parity, 2.0 on MNIST, 0.01 on QM9).
    \item Grokfast-MA and Grokfast-EMA \citep{lee2024grokfast} with their task-specific settings.
    \item $\perp$Grad \citep{prieto2025grokking}.
    \item CvAdamW \citep{pandev2026cvadamw} in its kappa and z-score forms, with its memorization gate on the running training accuracy (training loss for QM9). On QM9, the kappa form diverges without a cap, so its weight decay is capped at 1.0.
    \item Critical Windows \citep{ali2026critical}: weight decay only inside one window. We run 6 placements inside the budget plus the published window $[0.1T, 0.6T]$ and report the best per task.
    \item Constrained norm \citep{liu2023omnigrok}: the weights are projected onto the norm $\rho$ of a standard initialization before the first step and after every step, the same reference norm as the \pngwd{} gate but as a hard constraint.
    \item CPR \citep{franke2024cpr} with the Kappa-WS bound (warm start 1,000 steps) and with a bound set to the standard-initialization norm.
    \item Standard init (MNIST and QM9 only): the baseline trained from the standard initialization. It is an oracle that shows how fast the task is learned without the enlarged initialization.
\end{itemize}
StableMax \citep{prieto2025grokking} changes the loss function rather than the optimization, and did not reach the ModMul threshold under the Grokfast protocol in our runs, so we do not include it in the main tables. $\perp$Grad combined with the AdamW, WD decay collapsed on MNIST and is also excluded.

\subsection{Protocol and statistics}
Each run has a budget of 50,000 steps, except the MNIST baseline, which runs for 100,000 steps as in Grokfast because its final accuracy sets the MNIST threshold. ModMul and parity runs stop once they reach the threshold. All runs use one NVIDIA RTX 3060 Ti GPU shared by up to three runs, so run times are only indicative (\ref{app:repro}).

On MNIST, the validation set is the official test set, as in Grokfast and Omnigrok \citep{lee2024grokfast,liu2023omnigrok}; on QM9, it is the held-out half of the molecules. All methods are evaluated on the same schedule: every 10 steps during the first 3,000 steps on ModMul and 5,000 steps on the other tasks, and every 25 to 250 steps afterwards. Steps to threshold are therefore measured with the same precision for all methods. The validation set is used only to detect the threshold and to report the final metric; no checkpoint is selected.

We report the seeds that reach the threshold, the mean and standard deviation of their steps, the median over all seeds and the best seed; a failed seed is counted at the budget. Each method is compared with Grokfast-EMA, whose code and settings we follow, using the two-sided Mann-Whitney U test \citep{mann1947test}. The test uses only ranks and a failed seed always ranks last, so it remains valid with failed seeds and equals the Gehan test for censored data \citep{gehan1965generalized}. We do not correct for multiple comparisons: with 5 seeds, the p-value cannot fall much below 0.01, so any correction over many tests would leave no comparison significant. The p-values are exact without ties and use the normal approximation with tie correction otherwise, so two completely separated groups of 5 seeds can show 0.008 or 0.012.

\subsubsection{Settings of \pngwd{}}

\begin{table*}[!tp]
\caption{Settings of \pngwd{}. $\lambda_1$: Warm-up weight decay; $\lambda_2$: Comprehension weight decay. Values $a \rightarrow b$ use the exponential schedule of \Cref{eq:exp} over $L$ steps. Gate: on when the initial norm is above $1.01\rho$ (decided automatically). Gate settings, the same for all tasks: $\lnorm = 8$, $p = 2$, $c = 1$.}
\label{tab:png_settings}
\centering
\small
\begin{tabular}{llllrl}
\toprule
\textbf{Task} & \textbf{$s_1$ signal} & \textbf{$\lambda_1$} & \textbf{$\lambda_2$} & \textbf{$L$} & \textbf{Gate} \\
\midrule
ModMul & train acc $\ge 99\%$ & 0 & $0.01 \rightarrow 0.05$ (coupled L2) & 500 & off \\
MNIST & train acc $\ge 99\%$ & 0.01 & 0.01 & -- & on \\
QM9 & train loss $\le 0.01\,\mathrm{Var}(y)$ & 0 & 0.01 & -- & on \\
Sparse parity & train acc $\ge 99\%$ & 0 & $0.1 \rightarrow 1.0$ & 2,000 & off \\
\bottomrule
\end{tabular}
\end{table*}

\Cref{tab:png_settings} lists the task settings. The memorization threshold, the running-average factor and the gate settings ($\lnorm = 8$, $p = 2$, $c = 1$) are the same for all tasks and were not tuned per task. The gate strength $\lnorm = 8$ satisfies the no-overshoot condition of \Cref{prop:gate} even for an eightfold norm (\ref{app:theory}). The weight decays follow those of the baselines on each task, except the end value on ModMul, which was tuned by hand. \Cref{sec:sensitivity,sec:autowd} report the sensitivity to these choices and a rule that removes the hand-tuned decay.

% =============================================================================================
\section{Results}\label{sec:results}
% =============================================================================================
\subsection{Overview}

\begin{table*}[!tp]
\caption{Cross-task summary: seeds that reach the threshold and median steps to threshold over all seeds (non-reaching seeds counted at 50,000). Critical Windows (best): best of seven window placements per task (Appendix~\ref{app:hparams}). Bold: fastest median per task and most seeds overall. --: not applicable. $\uparrow$/$\downarrow$: higher/lower is better.}
\label{tab:summary}
\centering
\small
\begin{adjustbox}{max width=\linewidth}
\begin{tabular}{lrrrrrrrrr}
\toprule
 & \multicolumn{2}{c}{\textbf{ModMul}} & \multicolumn{2}{c}{\textbf{MNIST}} & \multicolumn{2}{c}{\textbf{QM9}} & \multicolumn{2}{c}{\textbf{Parity}} & \textbf{All} \\
\cmidrule(lr){2-3}\cmidrule(lr){4-5}\cmidrule(lr){6-7}\cmidrule(lr){8-9}
\textbf{Method} & \textbf{Seeds $\uparrow$} & \textbf{Median $\downarrow$} & \textbf{Seeds $\uparrow$} & \textbf{Median $\downarrow$} & \textbf{Seeds $\uparrow$} & \textbf{Median $\downarrow$} & \textbf{Seeds $\uparrow$} & \textbf{Median $\downarrow$} & \textbf{Seeds $\uparrow$} \\
\midrule
Baseline & 4/5 & 35,875 & 5/5 & 46,250 & 0/10 & $>$50k & 0/10 & $>$50k & 9/30 \\
AdamW, WD & 5/5 & 1,000 & 5/5 & 1,480 & 2/10 & $>$50k & 10/10 & 8,450 & 22/30 \\
Grokfast-MA & 5/5 & 1,640 & 5/5 & 1,350 & 3/10 & $>$50k & 10/10 & 15,750 & 23/30 \\
Grokfast-EMA & 5/5 & 1,100 & 5/5 & 1,390 & 7/10 & 32,125 & 7/10 & 39,900 & 24/30 \\
$\perp$Grad & 4/5 & 1,270 & 0/5 & $>$50k & 0/10 & $>$50k & 10/10 & \textbf{635} & 14/30 \\
CvAdamW (kappa) & 5/5 & 6,000 & 5/5 & 12,000 & 10/10 & 5,250 & 10/10 & 11,700 & \textbf{30/30} \\
CvAdamW (z-score) & 5/5 & 9,175 & 5/5 & 12,000 & 10/10 & 9,875 & 8/10 & 37,200 & 28/30 \\
Critical Windows (best) & 5/5 & 1,110 & 5/5 & 2,040 & 5/10 & 49,875 & 10/10 & 9,700 & 25/30 \\
Constrained norm & 5/5 & 13,400 & 5/5 & \textbf{30} & 10/10 & 295 & 0/10 & $>$50k & 20/30 \\
CPR (Kappa-WS) & 5/5 & 17,350 & 0/5 & $>$50k & 1/10 & $>$50k & 3/10 & $>$50k & 9/30 \\
CPR (standard-init bound) & 5/5 & 2,850 & 5/5 & 1,250 & 10/10 & 1,930 & 0/10 & $>$50k & 20/30 \\
Standard init (oracle) & -- & -- & 5/5 & \textbf{30} & 10/10 & \textbf{290} & -- & -- & -- \\
\pngwd{} (ours) & 5/5 & \textbf{540} & 5/5 & 410 & 10/10 & 740 & 10/10 & 9,050 & \textbf{30/30} \\
\bottomrule
\end{tabular}
\end{adjustbox}
\end{table*}

\begin{figure*}[!tp]
  \centering
  \includegraphics[width=0.8\linewidth]{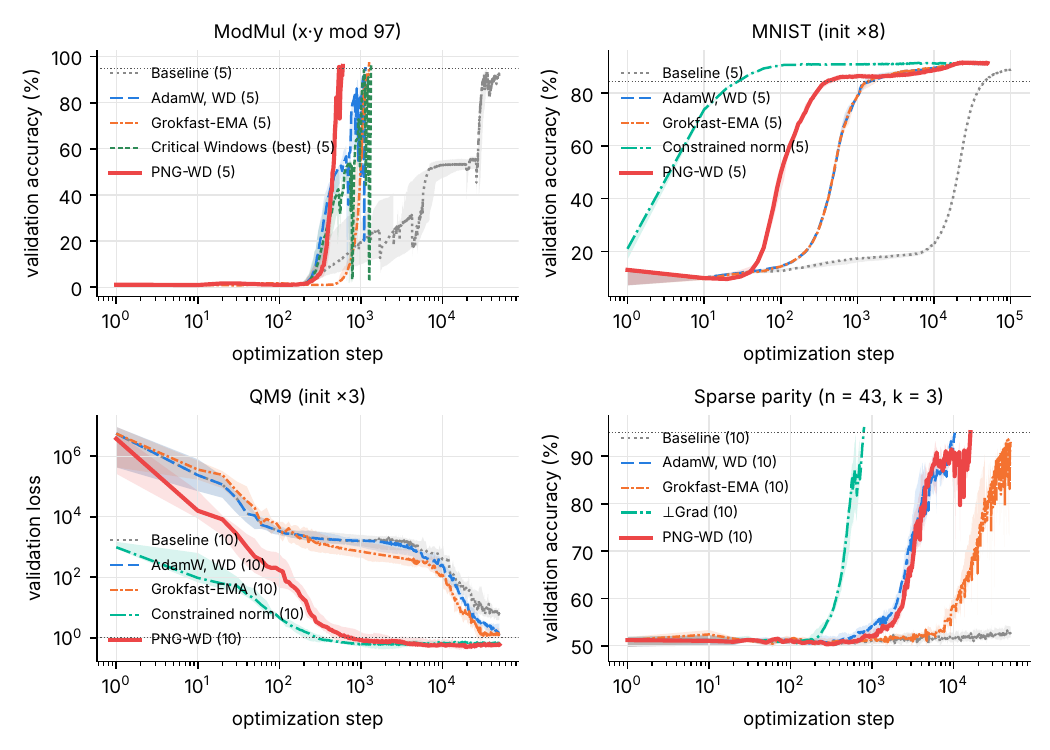}
  \caption{Validation accuracy (ModMul, MNIST, sparse parity) and validation loss (QM9) over training. Lines: median over seeds; bands: inter-quartile range; number of seeds in brackets. Dotted horizontal lines: the thresholds of \Cref{tab:tasks}. ModMul and parity runs stop at the threshold. On MNIST and QM9 the strongest other method is constrained norm, on parity it is $\perp$Grad.}
  \label{fig:curves}
\end{figure*}

\Cref{tab:summary} summarizes all methods on the four tasks and \Cref{fig:curves} shows the validation curves. Constrained norm is the fastest method on MNIST and QM9 but needs about 13,000 steps on ModMul and fails on parity, and $\perp$Grad is the fastest on parity but fails on MNIST and QM9. AdamW, WD is reliable on the standard-initialization tasks, but it and Grokfast-EMA are slow or fail on QM9. CvAdamW (kappa) reaches the threshold on every seed but is slower than \pngwd{} on every task (1.3 to 29 times in median steps).

\pngwd{} reaches the threshold on all 30 runs, is the fastest method on ModMul and never ranks below third. On the other three tasks, a specialized method is faster: constrained norm or the standard initialization on MNIST and QM9, and $\perp$Grad on parity (AdamW, WD is also faster on parity, by a margin that is not significant). Each of these fails on at least one other task.

\subsection{Modular multiplication}

\begin{table*}[!tp]
\caption{ModMul: steps to 95\% validation accuracy (5 seeds). Mean $\pm$ std over the seeds that reach the threshold; median over all seeds. Speed-up: mean steps of Grokfast-EMA divided by mean steps of the method. p: Mann-Whitney U against Grokfast-EMA on censored steps. Bottom: single runs published by Grokfast. $\uparrow$/$\downarrow$: higher/lower is better.}
\label{tab:modmul}
\centering
\small
\begin{adjustbox}{max width=\linewidth}
\begin{tabular}{lrrrrrr}
\toprule
\textbf{Method} & \textbf{Grokked $\uparrow$} & \textbf{Steps (mean $\pm$ std) $\downarrow$} & \textbf{Median $\downarrow$} & \textbf{Best seed $\downarrow$} & \textbf{Speed-up $\uparrow$} & \textbf{p} \\
\midrule
Baseline & 4/5 & $35{,}306 \pm 1{,}936$ & 35,875 & 32,775 & 0.03$\times$ & 0.008 \\
AdamW, WD & 5/5 & $1{,}020 \pm 85$ & 1,000 & 930 & 1.08$\times$ & 0.310 \\
Grokfast-MA & 5/5 & $1{,}905 \pm 1{,}348$ & 1,640 & 800 & 0.58$\times$ & 0.310 \\
Grokfast-EMA & 5/5 & $1{,}104 \pm 133$ & 1,100 & 900 & 1.00$\times$ & -- \\
$\perp$Grad & 4/5 & $1{,}142 \pm 541$ & 1,270 & 650 & 0.97$\times$ & 0.690 \\
CvAdamW (kappa) & 5/5 & $6{,}330 \pm 953$ & 6,000 & 5,575 & 0.17$\times$ & 0.008 \\
CvAdamW (z-score) & 5/5 & $9{,}545 \pm 809$ & 9,175 & 8,700 & 0.12$\times$ & 0.008 \\
Critical Windows (best) & 5/5 & $1{,}178 \pm 112$ & 1,110 & 1,090 & 0.94$\times$ & 0.528 \\
Constrained norm & 5/5 & $14{,}110 \pm 2{,}368$ & 13,400 & 11,850 & 0.08$\times$ & 0.008 \\
CPR (Kappa-WS) & 5/5 & $15{,}875 \pm 2{,}247$ & 17,350 & 13,200 & 0.07$\times$ & 0.008 \\
CPR (standard-init bound) & 5/5 & $3{,}652 \pm 2{,}621$ & 2,850 & 1,430 & 0.30$\times$ & 0.008 \\
\pngwd{} (ours) & 5/5 & $\mathbf{538 \pm 39}$ & \textbf{540} & \textbf{500} & \textbf{2.05}$\times$ & 0.012 \\
\midrule
\multicolumn{7}{l}{Reported by Grokfast \citep{lee2024grokfast}, one run} \\
Baseline & 1 run & 39,890 & & & & \\
Grokfast-MA & 1 run & 790 & & & & \\
Grokfast-EMA & 1 run & 910 & & & & \\
\bottomrule
\end{tabular}
\end{adjustbox}
\end{table*}

On ModMul, \pngwd{} is the fastest of all methods (\Cref{tab:modmul}). It reaches 95\% validation accuracy in $538 \pm 39$ steps, about twice as fast as Grokfast-EMA ($p = 0.012$) and AdamW, WD, and its slowest seed is faster than the fastest seed of every other method. Our Grokfast runs agree with the single runs published by Grokfast on ModMul and MNIST. AdamW, WD, Critical Windows and the gradient filters, which do not wait for memorization, are slower, and CvAdamW, whose decay follows a logit statistic, is slower still. Methods that bound the norm (constrained norm, CPR) are also slow on this task, because the initialization is already standard and the problem is not an excess norm. As expected from the first factor of \Cref{sec:causes}, what matters here is how soon a strong decay acts after memorization.

\subsection{MNIST}

\begin{table*}[!tp]
\caption{MNIST: steps to 84.40\% validation accuracy (95\% of the final validation accuracy of the baseline) and final validation accuracy after 50,000 steps (5 seeds). p: Mann-Whitney U against Grokfast-EMA. Bottom: single runs published by Grokfast, with their threshold of 85\% and their budget. $\uparrow$/$\downarrow$: higher/lower is better.}
\label{tab:mnist}
\centering
\small
\begin{adjustbox}{max width=\linewidth}
\begin{tabular}{lrrrrrr}
\toprule
\textbf{Method} & \textbf{Grokked $\uparrow$} & \textbf{Steps (mean $\pm$ std) $\downarrow$} & \textbf{Median $\downarrow$} & \textbf{p (steps)} & \textbf{Final val acc (\%) $\uparrow$} & \textbf{p (acc)} \\
\midrule
Baseline (100k steps) & 5/5 & $45{,}950 \pm 2{,}328$ & 46,250 & 0.012 & $88.84 \pm 0.24$ & 0.008 \\
AdamW, WD & 5/5 & $1{,}508 \pm 390$ & 1,480 & 1.000 & $90.97 \pm 0.22$ & 0.841 \\
Grokfast-MA & 5/5 & $1{,}388 \pm 302$ & 1,350 & 0.548 & $91.06 \pm 0.19$ & 0.398 \\
Grokfast-EMA & 5/5 & $1{,}528 \pm 328$ & 1,390 & -- & $90.96 \pm 0.27$ & -- \\
$\perp$Grad & 0/5 & $>$50,000 & $>$50k & 0.007 & $71.65 \pm 1.93$ & 0.008 \\
CvAdamW (kappa) & 5/5 & $12{,}000 \pm 306$ & 12,000 & 0.012 & $91.61 \pm 0.16$ & 0.016 \\
CvAdamW (z-score) & 5/5 & $11{,}900 \pm 285$ & 12,000 & 0.012 & $\mathbf{91.73 \pm 0.37}$ & 0.016 \\
Critical Windows (best) & 5/5 & $2{,}082 \pm 149$ & 2,040 & 0.016 & $89.97 \pm 0.55$ & 0.008 \\
Constrained norm & 5/5 & $\mathbf{30 \pm 0}$ & \textbf{30} & 0.007 & $91.13 \pm 0.13$ & 0.222 \\
CPR (Kappa-WS) & 0/5 & $>$50,000 & $>$50k & 0.007 & $74.51 \pm 1.64$ & 0.008 \\
CPR (standard-init bound) & 5/5 & $1{,}342 \pm 248$ & 1,250 & 0.222 & $90.20 \pm 0.88$ & 0.173 \\
Standard init (oracle) & 5/5 & $\mathbf{30 \pm 0}$ & \textbf{30} & 0.007 & $86.64 \pm 1.12$ & 0.008 \\
\pngwd{} (ours) & 5/5 & $464 \pm 104$ & 410 & 0.008 & $91.24 \pm 0.10$ & 0.151 \\
\midrule
\multicolumn{7}{l}{Reported by Grokfast \citep{lee2024grokfast}, one run} \\
Baseline & 1 run & 44,022 & & & 89.8 & \\
Grokfast-EMA & 1 run & 2,001 & & & 91.2 & \\
\bottomrule
\end{tabular}
\end{adjustbox}
\end{table*}

\Cref{tab:mnist} shows the MNIST results. \pngwd{} reaches the threshold in $464 \pm 104$ steps, about three times faster than Grokfast-EMA ($p = 0.008$), and has the highest final accuracy among the methods that reach the threshold within 2,000 steps. Constrained norm and the standard-initialization oracle reach the threshold almost at once, because they start at or are forced to a normal norm. Both, however, end lower, the oracle by several points, so the fastest method to the threshold is not the one with the best final accuracy. CvAdamW ends highest but is much slower.

\begin{figure*}[!tp]
  \centering
  \includegraphics[width=\linewidth]{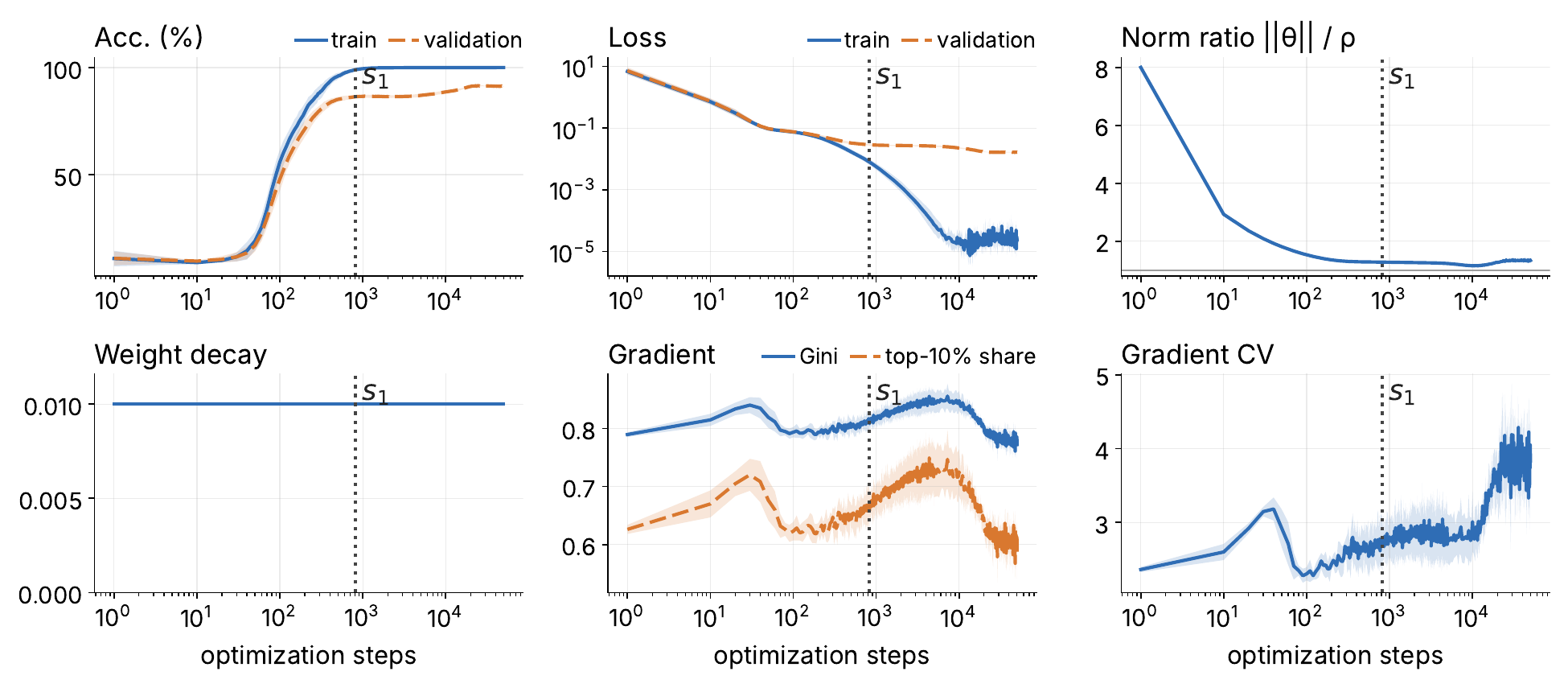}
  \caption{Training dynamics of \pngwd{} on MNIST (mean $\pm$ std over 5 seeds). The norm gate removes most of the 8 times excess norm within about 100 steps; the validation accuracy rises at the same time and crosses the threshold before $s_1$.}
  \label{fig:dyn_mnist}
\end{figure*}

$\perp$Grad and CPR (Kappa-WS) do not reach the threshold: they do not remove the excess norm. Here the delay comes from the excess norm, and the methods differ in how fast they remove it. A strong constant decay, as in AdamW, WD and Grokfast, needs over a thousand steps, while the gate of \pngwd{} removes most of it within about 100 steps (\Cref{fig:dyn_mnist}).

\subsection{QM9}

\begin{table*}[!tp]
\caption{QM9: steps to validation loss $\le 1.0$, minimum validation loss over 50,000 steps (the Grokfast metric) and final validation loss (10 seeds). p: Mann-Whitney U against Grokfast-EMA. $\uparrow$/$\downarrow$: higher/lower is better.}
\label{tab:qm9}
\centering
\small
\begin{adjustbox}{max width=\linewidth}
\begin{tabular}{lrrrrrr}
\toprule
\textbf{Method} & \textbf{Grokked $\uparrow$} & \textbf{Steps (mean $\pm$ std) $\downarrow$} & \textbf{Median $\downarrow$} & \textbf{Min val loss $\downarrow$} & \textbf{p (loss)} & \textbf{Final val loss $\downarrow$} \\
\midrule
Baseline & 0/10 & $>$50,000 & $>$50k & $5.77 \pm 4.34$ & 0.002 & $8.37 \pm 6.87$ \\
AdamW, WD & 2/10 & $36{,}750 \pm 12{,}728$ & $>$50k & $1.53 \pm 0.78$ & 0.045 & $2.49 \pm 2.58$ \\
Grokfast-MA & 3/10 & $34{,}167 \pm 12{,}238$ & $>$50k & $2.10 \pm 1.37$ & 0.212 & $2.66 \pm 1.70$ \\
Grokfast-EMA & 7/10 & $28{,}821 \pm 5{,}951$ & 32,125 & $1.50 \pm 1.95$ & -- & $2.85 \pm 3.30$ \\
$\perp$Grad & 0/10 & $>$50,000 & $>$50k & $138 \pm 291$ & 0.001 & $4{,}050 \pm 5{,}850$ \\
CvAdamW (kappa) & 10/10 & $5{,}280 \pm 1{,}083$ & 5,250 & $0.509 \pm 0.080$ & $<$0.001 & $0.660 \pm 0.153$ \\
CvAdamW (z-score) & 10/10 & $13{,}900 \pm 10{,}011$ & 9,875 & $0.543 \pm 0.183$ & 0.006 & $0.682 \pm 0.130$ \\
Critical Windows (best) & 5/10 & $32{,}850 \pm 9{,}509$ & 49,875 & $2.33 \pm 2.39$ & 0.427 & $3.53 \pm 3.57$ \\
Constrained norm & 10/10 & $322 \pm 186$ & 295 & $0.494 \pm 0.124$ & $<$0.001 & $0.676 \pm 0.114$ \\
CPR (Kappa-WS) & 1/10 & 33,500 & $>$50k & $5.90 \pm 6.11$ & 0.017 & $14.5 \pm 22.9$ \\
CPR (standard-init bound) & 10/10 & $2{,}011 \pm 902$ & 1,930 & $0.510 \pm 0.187$ & 0.006 & $0.638 \pm 0.186$ \\
Standard init (oracle) & 10/10 & $\mathbf{321 \pm 187}$ & \textbf{290} & $\mathbf{0.477 \pm 0.107}$ & $<$0.001 & $0.632 \pm 0.155$ \\
\pngwd{} (ours) & 10/10 & $5{,}025 \pm 8{,}795$ & 740 & $0.488 \pm 0.203$ & 0.005 & $0.650 \pm 0.191$ \\
\bottomrule
\end{tabular}
\end{adjustbox}
\end{table*}

As shown in \Cref{tab:qm9}, the baseline does not reach the loss threshold on any seed, and Grokfast-EMA reaches it on most seeds but only late in training. AdamW, WD and Critical Windows reach it on at most half of the seeds, while CvAdamW (kappa) reaches it on every seed but is slow. \pngwd{} reaches it on all 10 seeds with a median of 740 steps and a minimum validation loss of $0.488 \pm 0.203$, about three times lower than that of Grokfast-EMA ($p = 0.005$). Constrained norm and the standard-initialization oracle are faster, with a similar minimum loss. The QM9 losses published by Grokfast use a different target scale and are not comparable to ours.

The mean steps of \pngwd{} are dominated by two seeds that are slow under every \pngwd{} variant we tested, so the median is the more informative statistic here. These seeds are not hard in themselves: from the standard initialization they reach the threshold within a few hundred steps. With \pngwd{}, their validation loss stays high early in training, and their small remaining excess norm is removed slowly, because the gate with $p = 2$ is weak near $\rho$ (\ref{app:theory}).

As on MNIST, the fast methods are those that bring the norm close to $\rho$ early: constrained norm projects the weights at step 0, CPR with a standard-initialization bound keeps them below that norm, and \pngwd{} shrinks them with the gate. The fixed-decay methods are slower here than on MNIST because the QM9 decay is small, so the excess norm stays for most of the run.

\subsection{Sparse parity}

\begin{table*}[!tp]
\caption{Sparse parity ($n = 43$, $k = 3$): steps to 95\% validation accuracy (10 seeds). p: Mann-Whitney U against Grokfast-EMA. $\uparrow$/$\downarrow$: higher/lower is better.}
\label{tab:parity}
\centering
\small
\begin{adjustbox}{max width=\linewidth}
\begin{tabular}{lrrrrrr}
\toprule
\textbf{Method} & \textbf{Grokked $\uparrow$} & \textbf{Steps (mean $\pm$ std) $\downarrow$} & \textbf{Median $\downarrow$} & \textbf{Best seed $\downarrow$} & \textbf{Speed-up $\uparrow$} & \textbf{p} \\
\midrule
Baseline & 0/10 & $>$50,000 & $>$50k & -- & -- & 0.002 \\
AdamW, WD & 10/10 & $7{,}391 \pm 2{,}697$ & 8,450 & 3,930 & 4.61$\times$ & $<$0.001 \\
Grokfast-MA & 10/10 & $14{,}394 \pm 4{,}297$ & 15,750 & 3,540 & 2.37$\times$ & $<$0.001 \\
Grokfast-EMA & 7/10 & $34{,}086 \pm 8{,}780$ & 39,900 & 24,100 & 1.00$\times$ & -- \\
$\perp$Grad & 10/10 & $\mathbf{666 \pm 83}$ & \textbf{635} & \textbf{570} & \textbf{51.18}$\times$ & $<$0.001 \\
CvAdamW (kappa) & 10/10 & $12{,}970 \pm 4{,}310$ & 11,700 & 7,900 & 2.63$\times$ & $<$0.001 \\
CvAdamW (z-score) & 8/10 & $34{,}662 \pm 7{,}291$ & 37,200 & 25,600 & 0.98$\times$ & 0.849 \\
Critical Windows (best) & 10/10 & $10{,}830 \pm 2{,}973$ & 9,700 & 8,700 & 3.15$\times$ & $<$0.001 \\
Constrained norm & 0/10 & $>$50,000 & $>$50k & -- & -- & 0.002 \\
CPR (Kappa-WS) & 3/10 & $43{,}733 \pm 2{,}673$ & $>$50k & 41,900 & 0.78$\times$ & 0.029 \\
CPR (standard-init bound) & 0/10 & $>$50,000 & $>$50k & -- & -- & 0.002 \\
\pngwd{} (ours) & 10/10 & $9{,}337 \pm 4{,}096$ & 9,050 & 4,280 & 3.65$\times$ & $<$0.001 \\
\bottomrule
\end{tabular}
\end{adjustbox}
\end{table*}

Sparse parity is trained from a standard initialization, so the gate of \pngwd{} stays off and the method reduces to phased weight decay (\Cref{tab:parity}). It reaches 95\% on all 10 seeds in $9{,}337 \pm 4{,}096$ steps, not significantly different from AdamW, WD ($p = 0.47$) and more than three times faster than Grokfast-EMA, which fails on 3 seeds. $\perp$Grad is by far the fastest method on this task. Critical Windows and CvAdamW (kappa) also reach the threshold on every seed but are slower, and constrained norm and CPR with a standard-initialization bound never reach it. The 95\% threshold is close to the final accuracy of most methods, so we also report the 90\% threshold in \ref{app:parity90}, where the ranking is the same.

On this task \pngwd{} is not faster than the best baselines; its advantage is reliability and a gate that does no harm. The norm must grow before the model generalizes (\ref{app:dynamics}), so methods that cap the norm fail on every seed, and turning the \pngwd{} gate on makes 4 of 10 seeds fail (\Cref{tab:ablation}). Because the gate switches itself off, \pngwd{} keeps the speed of the best weight decay baseline here while using the same rule that makes it fast on MNIST and QM9. With the automatic Comprehension decay from the largest start value, it is also faster than AdamW, WD on this task (\Cref{sec:autowd}).

% =============================================================================================
\section{Ablation and Further Experiments}\label{sec:ablation}
% =============================================================================================
This section first removes or changes each component of \pngwd{}, then varies its settings, evaluates the automatic Comprehension decay and the initialization scale, and finally studies the optional Stabilization phase.

\subsection{Ablation of the components}
Each ablation makes a single change to \pngwd{} and keeps everything else, including the seeds. \Cref{tab:ablation} reports the variants that test the phases, the memorization step and the gate; further variants of the gate and of the memorization detector are in \Cref{tab:ablation_extra} (\ref{app:ablation}).

\begin{table*}[!tp]
\caption{Ablation of \pngwd{}. Each cell: seeds that reach the threshold and change of mean steps relative to \pngwd{} (failed seeds counted at 50,000); MNIST cells also give the final validation accuracy, QM9 cells the minimum validation loss. *: $p < 0.05$ (Mann-Whitney U against \pngwd{}). --: not run (the variant equals \pngwd{} on that task or was not part of the ablation for it). Further variants are in \Cref{tab:ablation_extra}. $^{a}$The decay keeps its Warm-up value of 0, so this variant trains without weight decay.}
\label{tab:ablation}
\centering
\small
\begin{adjustbox}{max width=\linewidth}
\begin{tabular}{lllll}
\toprule
\textbf{Variant} & \textbf{ModMul} & \textbf{MNIST} & \textbf{QM9} & \textbf{Parity} \\
\midrule
\pngwd{} (reference) & 5/5, 538 steps & 5/5, 464 steps, 91.24\% & 10/10, loss 0.488 & 10/10, 9,337 steps \\
\midrule
Comprehension WD not raised$^{a}$ & 4/5, +7,009\%* & -- & -- & 0/10* \\
Comprehension WD from step 0 & 0/5* & -- & -- & 10/10, $-5\%$ \\
Fixed $s_1 = 0.5 \times$ online & 4/5 & -- & -- & -- \\
Fixed $s_1 = 2 \times$ online & 5/5, +51\%* & -- & -- & -- \\
No norm gate & -- & 5/5, +9,803\%*, 85.39\% & 1/10*, loss 2.20 & -- \\
Gate on with a standard init & 5/5, $-1\%$ & -- & -- & 6/10, +182\% \\
+ Grokfast-EMA in Comprehension & 5/5, $-5\%$ & 5/5, $0\%$, 91.52\% & -- & 4/10*, +377\% \\
\bottomrule
\end{tabular}
\end{adjustbox}
\end{table*}

On the standard-initialization tasks, not raising the decay after $s_1$, which here means training without weight decay, returns ModMul to the baseline (about 35,000 steps) and prevents grokking on parity. Starting the decay at step 0 prevents grokking on ModMul and has no effect on parity. On the enlarged-initialization tasks, removing the gate returns MNIST to the baseline and lets only 1 of 10 QM9 seeds reach the threshold. The phases thus matter on the standard-initialization tasks and the gate on the enlarged ones.

The online memorization step matters: fixing $s_1$ at twice the detected step slows ModMul by 51\%, and at half the detected step one seed fails. Turning the gate on with a standard initialization is harmless on ModMul but makes 4 of 10 parity seeds fail, which supports the self-disabling rule. Adding Grokfast-EMA in the Comprehension phase has no significant effect on ModMul and MNIST and makes 6 of 10 parity seeds fail. A gradient filter therefore does not help once the decay is raised at the right time.

\subsection{Sensitivity to the settings of \pngwd{}}\label{sec:sensitivity}
We vary one setting of \pngwd{} at a time and keep all others at their defaults. The phase settings are tested on ModMul, where the phases drive generalization, and the gate settings on MNIST, where the gate does (\Cref{tab:sensitivity} and \Cref{tab:sens_gate} in \ref{app:ablation}). Most settings matter little: the detection of $s_1$, the shape of the decay rise and, with the default power, the gate strength can each vary over a wide range with a small change in steps. Two settings matter: the Comprehension decay, which the automatic rule of \Cref{sec:autowd} addresses, and the power of the gate.

\begin{table}[!tbp]
\caption{Sensitivity on ModMul: steps to 95\% validation accuracy (mean $\pm$ std, 5 seeds). Shape: form of the Comprehension weight decay rise from 0.01 to 0.05. Running-average factor: smoothing of the training accuracy used to detect $s_1$. Default marked with *. $\uparrow$/$\downarrow$: higher/lower is better.}
\label{tab:sensitivity}
\centering
\small
\begin{adjustbox}{max width=\linewidth}
\begin{tabular}{lrr}
\toprule
\textbf{Setting} & \textbf{Grokked $\uparrow$} & \textbf{Steps $\downarrow$} \\
\midrule
$s_1$ threshold 90\% & 5/5 & $516 \pm 32$ \\
$s_1$ threshold 95\% & 5/5 & $528 \pm 31$ \\
$s_1$ threshold 99\%* & 5/5 & $538 \pm 39$ \\
$s_1$ threshold 99.9\% & 5/5 & $560 \pm 38$ \\
Comprehension WD $\times 0.25$ & 5/5 & $680 \pm 54$ \\
Comprehension WD $\times 4$ & 0/5 & -- \\
\midrule
Shape: exponential* & 5/5 & $538 \pm 39$ \\
Shape: linear & 5/5 & $584 \pm 49$ \\
Shape: cosine & 5/5 & $602 \pm 36$ \\
Shape: jump to $\lambda_2^{\mathrm{end}}$ at $s_1$ & 5/5 & $508 \pm 31$ \\
\midrule
Running-average factor 0.5 & 5/5 & $528 \pm 31$ \\
Running-average factor 0.9* & 5/5 & $538 \pm 39$ \\
Running-average factor 0.99 & 5/5 & $882 \pm 30$ \\
\bottomrule
\end{tabular}
\end{adjustbox}
\end{table}

On ModMul, the threshold and smoothing of the $s_1$ detector change the steps little unless the smoothing is so strong that it delays $s_1$, and the shape of the decay rise matters little. The Comprehension decay is the exception: a smaller value slows the method, and a much larger one prevents grokking. On MNIST, with $p = 2$ the gate is fast and accurate over an eightfold range of strength. A lower power removes the initial excess more slowly, and a higher power makes strong gates overshoot below $\rho$, which slows training and lowers the final accuracy. A threshold factor $c$ above 1 trades a few steps for slightly higher accuracy; the default ($\lnorm = 8$, $p = 2$, $c = 1$) favors speed. Since MNIST reaches the threshold before $s_1$, the Comprehension decay has no effect there.

\subsection{Choosing the Comprehension decay automatically}\label{sec:autowd}
The Comprehension decay is the most sensitive setting of \pngwd{} (\Cref{sec:sensitivity}), so we test whether the automatic rule of \Cref{sec:method} can replace the hand-tuned schedule. The rule is run on ModMul (5 seeds) and sparse parity (10 seeds) from 0.25, 1 and 4 times the tuned start value ($\lambda_2^{\mathrm{start}} = 0.01$ on ModMul and 0.1 on parity), with all other settings unchanged. All 45 runs reach the threshold, and the start value becomes much less critical than with the fixed schedule (\Cref{tab:autowd}).

\begin{table*}[!tp]
\caption{Automatic Comprehension decay. Start: multiple of the tuned start value. Held decay: value at which the rule stops raising the decay (median and range over seeds). Steps: steps to 95\% validation accuracy (mean $\pm$ std); p: Mann-Whitney U against \pngwd{} with the tuned schedule, not computed for the fixed-schedule rows. Bottom rows: the fixed schedule scaled by the same factors (\Cref{tab:sensitivity}). $\uparrow$/$\downarrow$: higher/lower is better.}
\label{tab:autowd}
\centering
\small
\begin{adjustbox}{max width=\linewidth}
\begin{tabular}{llrrrr}
\toprule
\textbf{Task} & \textbf{Start} & \textbf{Grokked $\uparrow$} & \textbf{Held decay} & \textbf{Steps $\downarrow$} & \textbf{p} \\
\midrule
ModMul & $\times 0.25$ & 5/5 & 0.0075 [0.0062, 0.0090] & $784 \pm 50$ & 0.012 \\
 & $\times 1$ & 5/5 & 0.021 [0.021, 0.021] & $608 \pm 43$ & 0.059 \\
 & $\times 4$ & 5/5 & 0.040 [0.040, 0.040] & $528 \pm 38$ & 0.60 \\
 & tuned schedule & 5/5 & $0.01 \rightarrow 0.05$ & $538 \pm 39$ & -- \\
 & fixed schedule $\times 0.25$ & 5/5 & $0.0025 \rightarrow 0.0125$ & $680 \pm 54$ & -- \\
 & fixed schedule $\times 4$ & 0/5 & $0.04 \rightarrow 0.2$ & -- & -- \\
\midrule
Parity & $\times 0.25$ & 10/10 & 1.15 [0.80, 1.66] & $7{,}904 \pm 2{,}469$ & 0.45 \\
 & $\times 1$ & 10/10 & 1.85 [1.28, 2.22] & $7{,}910 \pm 3{,}133$ & 0.36 \\
 & $\times 4$ & 10/10 & 3.27 [2.06, 3.57] & $\mathbf{4{,}656 \pm 1{,}272}$ & 0.006 \\
 & tuned schedule & 10/10 & $0.1 \rightarrow 1.0$ & $9{,}337 \pm 4{,}096$ & -- \\
\bottomrule
\end{tabular}
\end{adjustbox}
\end{table*}

The rule works because it stops raising the decay once the decay starts to act, instead of following a schedule to a fixed end value. On ModMul, the fixed schedule from four times the start value rises to 0.2 and fails on every seed, while the rule holds the decay at 0.04 and is as fast as the tuned schedule. On parity, the rule settles mostly above the tuned end value of 1.0. The largest start value is twice as fast as the tuned schedule ($p = 0.006$), so our hand-chosen parity schedule was likely not the best.

A start value that is too small, however, is slower, because the loss rises before the decay reaches the tuned range and the rule holds a small value (46\% more steps on ModMul). The rule replaces the choice of $\lambda_2$ by three constants (factor 1.2, every 50 steps, ratio 2), which we did not vary, and we did not test the stability of the held decay after grokking.

\subsection{Robustness to the initialization scale}\label{sec:initscale}
\begin{figure*}[!tp]
  \centering
  \includegraphics[width=\linewidth]{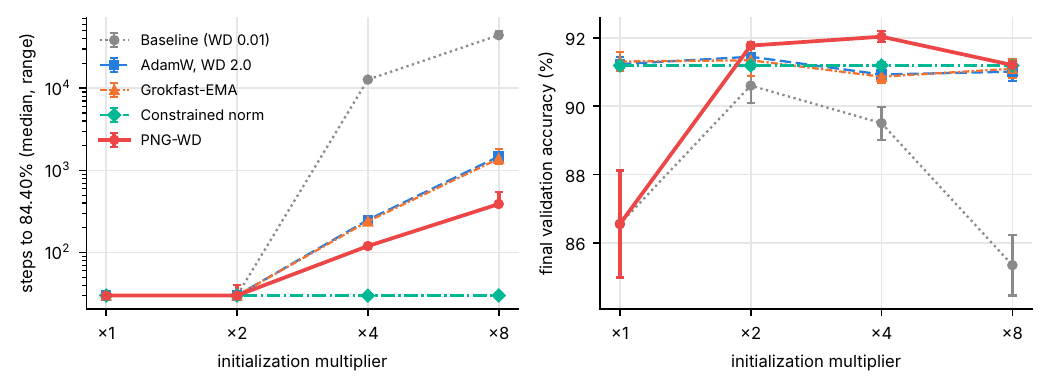}
  \caption{MNIST with initialization multipliers $\times 1$ to $\times 8$ (3 seeds). Left: steps to 84.40\% validation accuracy (95\% of the final accuracy of the baseline) (median and range, log scale). Right: final validation accuracy after 50,000 steps (mean $\pm$ std). The \pngwd{} gate is off at $\times 1$ and on from $\times 2$. \pngwd{} without its gate equals the baseline at every scale and is not shown.}
  \label{fig:initscale}
\end{figure*}

We test whether one gate setting works for different amounts of excess norm by training MNIST from initializations multiplied by 1, 2, 4 and 8 (3 seeds), with the same settings at every scale. \Cref{fig:initscale} shows the steps to the 84.40\% threshold and the final validation accuracy. The default gate ($\lnorm = 8$, $p = 2$, $c = 1$) works from a twofold to an eightfold excess without retuning. \pngwd{} is the fastest method that keeps the enlarged initialization and has the highest or equal-highest final accuracy at every enlarged scale.

The baseline's delay grows sharply with the scale, from 30 steps at $\times 2$ to about 44,000 at $\times 8$. AdamW, WD and Grokfast-EMA shorten it, and \pngwd{} is two to four times faster than both at $\times 4$ and $\times 8$. Without its gate, \pngwd{} equals the baseline at every scale, so all of the gain comes from the gate. Constrained norm reaches the threshold in 30 steps at every scale because projecting onto $\rho$ before the first step erases the enlarged initialization. The same hard constraint makes it slow on ModMul and fail on parity (\Cref{tab:summary}).

At $\times 1$ the gate is off, as designed, and \pngwd{} reduces to the baseline with the MNIST decay of 0.01. It reaches the threshold at once but ends about five points below AdamW, WD and Grokfast-EMA, which use a decay of 2.0. Here the gate is the effective regularizer, and the phase decay alone cannot replace it. A per-task Comprehension decay or a gate acting slightly below $\rho$ ($c < 1$) would close this gap; we leave this to future work.

\subsection{The Stabilization phase}\label{sec:phase3}

\begin{table*}[!tp]
\caption{Stability after the threshold (3 seeds): 5,000 steps on ModMul and sparse parity (top) and 20,000 steps on ModMul (bottom). Drops: mean number of times the validation accuracy falls from at least 90\% to below 90\%. Minimum: lowest validation accuracy after the threshold over all seeds. Below 95\%: share of evaluations under 95\%. Final: validation accuracy at the last step (mean $\pm$ std). $\uparrow$/$\downarrow$: higher/lower is better.}
\label{tab:post}
\centering
\small
\begin{adjustbox}{max width=\linewidth}
\begin{tabular}{llrrrr}
\toprule
\textbf{Task} & \textbf{Method} & \textbf{Drops $\downarrow$} & \textbf{Minimum (\%) $\uparrow$} & \textbf{Below 95\% $\downarrow$} & \textbf{Final (\%) $\uparrow$} \\
\midrule
\multicolumn{6}{l}{5,000 steps after the threshold} \\
ModMul & AdamW, WD & 8.3 & 2.3 & 4.6\% & $99.94 \pm 0.10$ \\
 & Grokfast-EMA & 9.0 & 13.4 & 5.8\% & $99.74 \pm 0.45$ \\
 & \pngwd{} (two phases) & 16.7 & 0.7 & 68.6\% & $0.77 \pm 0.00$ \\
 & + Stabilization: LR $\times 0.1$ & \textbf{0.7} & \textbf{84.0} & \textbf{0.4\%} & $\mathbf{99.99 \pm 0.02}$ \\
 & + Stabilization: WD 0 & 3.7 & 1.1 & 4.4\% & $100.00 \pm 0.00$ \\
 & + Stabilization: WD $\times 4$ & 2.7 & 0.0 & 99.0\% & $1.01 \pm 0.00$ \\
\midrule
Parity & AdamW, WD & 0.7 & 85.8 & 27.6\% & $97.57 \pm 4.21$ \\
 & $\perp$Grad & \textbf{0.0} & \textbf{95.5} & \textbf{0.0\%} & $\mathbf{100.00 \pm 0.00}$ \\
 & \pngwd{} (two phases) & \textbf{0.0} & 90.1 & 32.0\% & $99.53 \pm 0.81$ \\
 & + Stabilization: LR $\times 0.1$ & 0.3 & 83.6 & 44.8\% & $94.60 \pm 4.10$ \\
 & + Stabilization: WD 0 & \textbf{0.0} & 91.1 & 29.4\% & $96.20 \pm 0.96$ \\
 & + Stabilization: WD $\times 2$ & 2.0 & 57.0 & 62.7\% & $93.83 \pm 4.34$ \\
\midrule
\multicolumn{6}{l}{20,000 steps after the threshold} \\
ModMul & Grokfast-EMA & 10.7 & 13.4 & 2.4\% & $\mathbf{100.00 \pm 0.00}$ \\
 & \pngwd{} + Stabilization: LR $\times 0.1$ & \textbf{7.0} & \textbf{54.7} & \textbf{1.2\%} & $\mathbf{100.00 \pm 0.00}$ \\
 & \pngwd{} + Stabilization: LR $\times 0.1$, WD $\times 0.1$ & 14.3 & 18.6 & 2.2\% & $90.61 \pm 16.26$ \\
\bottomrule
\end{tabular}
\end{adjustbox}
\end{table*}

We test whether \pngwd{} stays stable when training continues after generalization, and whether the optional Stabilization phase helps. The phase starts at $s_2$, once the validation metric has stayed above the threshold for a short time, and either lowers the learning rate by 10 or rescales the weight decay. The level is 95\% on ModMul and parity; on MNIST and QM9 the condition must also hold for 2,000 steps. It is needed only with a strong Comprehension decay and long training, as on ModMul; there, lowering the learning rate prevents a late collapse, while on the other tasks the phase brings no gain (\Cref{tab:post,tab:phase3}).

On ModMul, two-phase \pngwd{} collapses within about 1,500 steps after grokking: the strong decay keeps shrinking the weights until the model can no longer represent the task (\Cref{tab:post}, top). Lowering the learning rate at $s_2$ slows this shrinkage tenfold and prevents the collapse, with fewer accuracy drops than AdamW, WD and Grokfast-EMA. Removing the decay leaves deep drops, and raising it makes every seed collapse. Over 20,000 steps, the learning-rate drop still ends at 100\% on every seed, with short drops that are fewer and shallower than those of Grokfast-EMA. Lowering the decay as well makes the drops deeper and leaves one seed in a drop (\Cref{tab:post}, bottom).

On sparse parity, two-phase \pngwd{} is already stable, and every variant lowers the final accuracy. On MNIST, no variant improves the final accuracy and the learning-rate drop lowers it, and on QM9 the variants reduce only the spread of the minimum loss over seeds. We therefore use two phases when training stops at generalization, and add the Stabilization phase with a learning-rate drop only for longer training with a strong decay.

% =============================================================================================
\section{Training Dynamics}\label{sec:dynamics}
% =============================================================================================
\begin{figure*}[!tp]
  \centering
  \includegraphics[width=\linewidth]{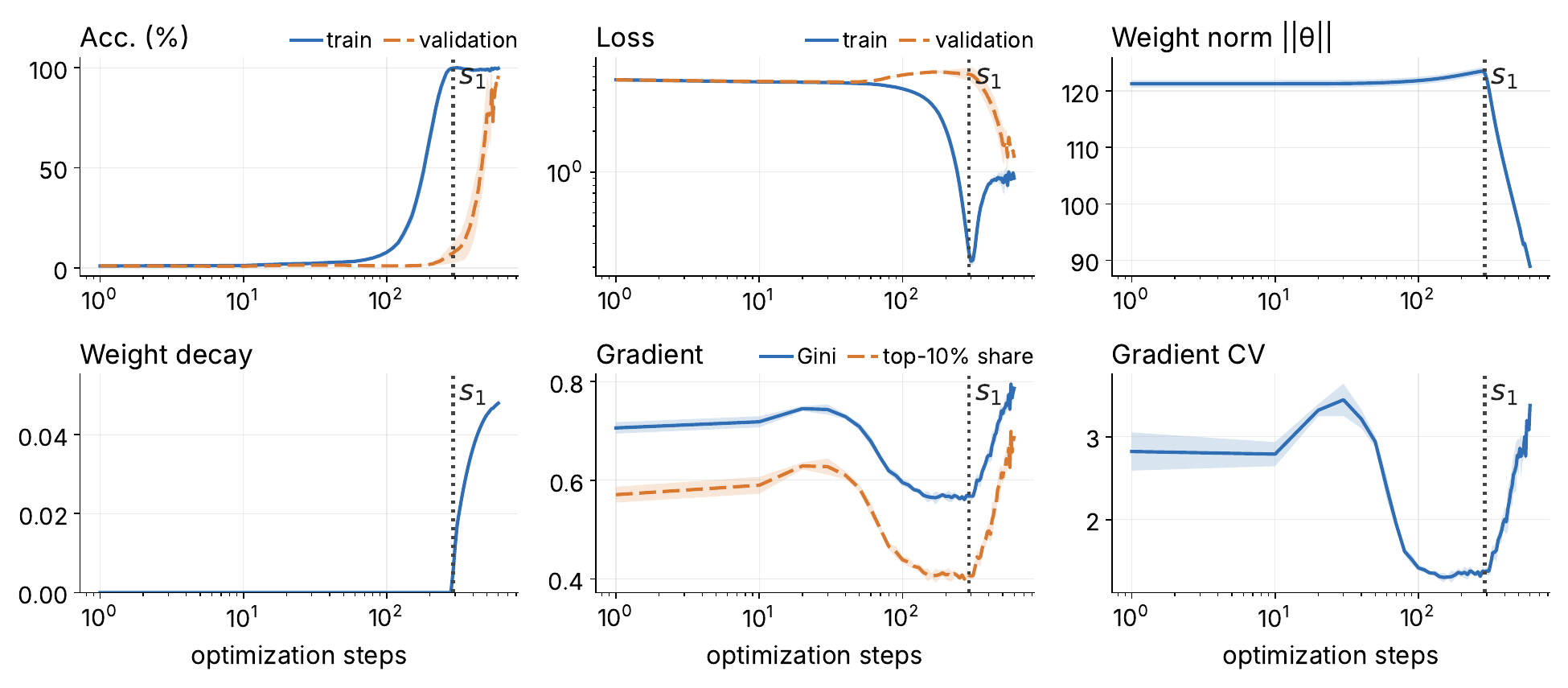}
  \caption{Training dynamics of \pngwd{} on ModMul (mean $\pm$ std over 5 seeds). Panels: training and validation accuracy and loss, weight norm, weight decay $\lambda(s)$, gradient Gini coefficient and top-10\% share, and gradient coefficient of variation. Dotted line: mean $s_1$. The gate is off on this task, so the third panel shows the weight norm $\|\theta\|$ instead of the norm ratio.}
  \label{fig:dyn_modmul}
\end{figure*}

\subsection{Weight norm and weight decay}
\Cref{fig:dyn_modmul} (ModMul) and \Cref{fig:dyn_mnist} (MNIST) show the two regimes. On ModMul, the model memorizes at a median $s_1$ of 291 steps while the validation accuracy is still near chance. The weight decay then rises, and the validation accuracy follows within about 250 steps. The training loss rises again after $s_1$ while the validation loss falls: the rising weight decay gives up some training fit in exchange for a smaller norm. On MNIST, the gate brings the norm ratio from 8 to about 1.3 within a few hundred steps. The threshold is crossed before the median $s_1$ of 774 steps, so the gain comes from the gate alone. The dynamics on QM9 and sparse parity are in \ref{app:dynamics}.

\subsection{Gradient inequality across methods}\label{sec:gradients}

\begin{figure*}[!tp]
  \centering
  \includegraphics[width=\linewidth]{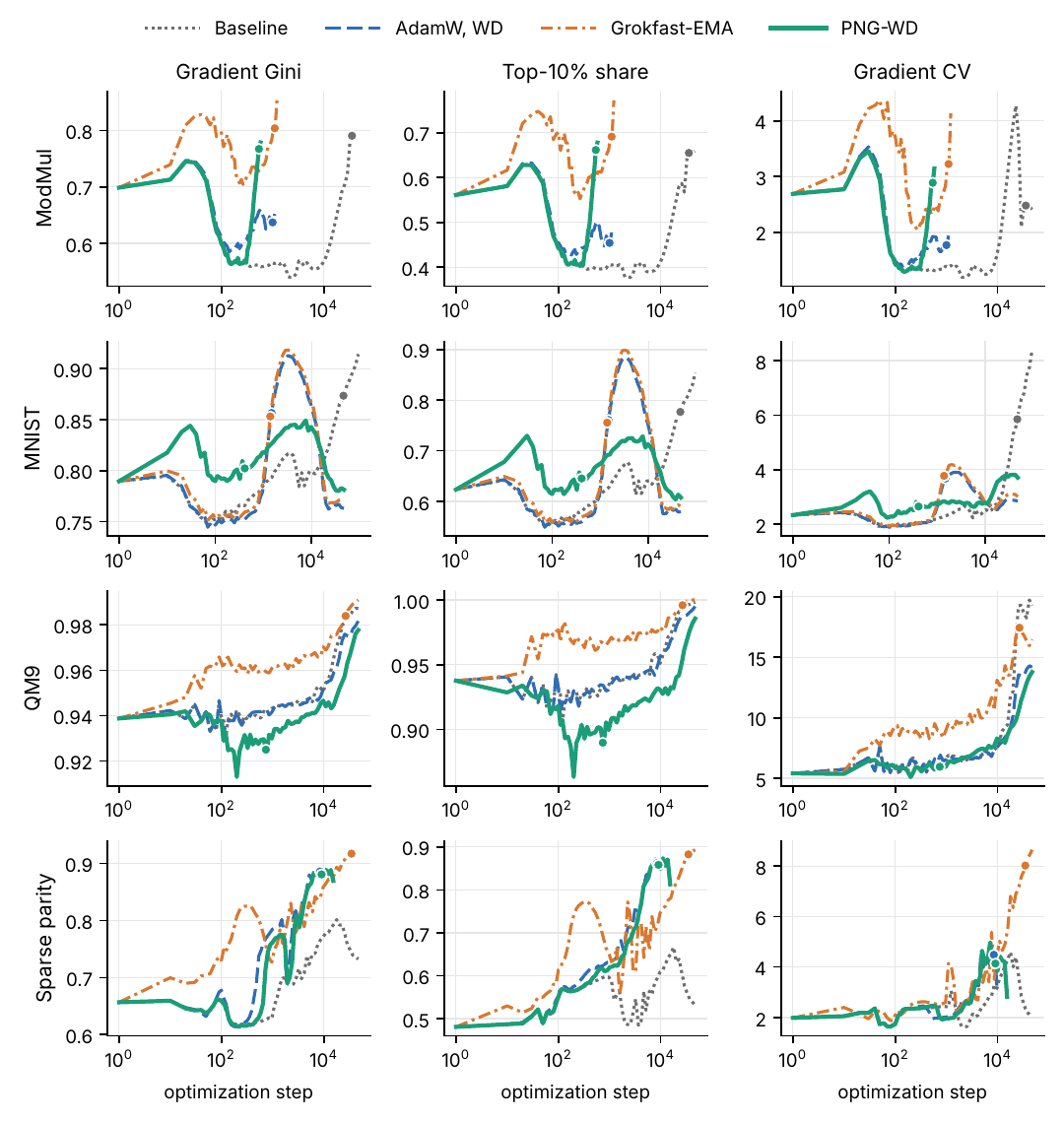}
  \caption{Gradient inequality over training (median over seeds, log step axis). Rows: tasks; columns: Gini coefficient, top-10\% share and coefficient of variation of the absolute loss gradient. Dots: median step at which each method reaches the threshold of \Cref{tab:tasks} (shown when more than half of the seeds reach it). ModMul and parity runs stop at the threshold, except for the baseline and the seeds that do not reach it.}
  \label{fig:gradients}
\end{figure*}
To describe how the gradient is distributed over the weights, we track three inequality measures of the absolute entries $g_1, \dots, g_n$ of the loss gradient: the coefficient of variation $\mathrm{CV} = \sigma_g / (\mu_g + \epsilon)$ \citep{abdi2010coefficient}, the Gini coefficient \citep{dorfman1979formula}
\begin{equation}
  \mathrm{Gini} = \frac{\sum_{i=1}^{n} (2i - n - 1)\, g_{(i)}}{n \sum_{i=1}^{n} g_{(i)} + \epsilon},
\end{equation}
where $g_{(1)} \le \dots \le g_{(n)}$ are the same entries sorted in ascending order, and the share of the total gradient magnitude held by the largest 10\% of entries. A value near 0 means that all weights receive similar gradients; a high value means that a few weights receive most of the gradient. The measures are computed on the raw loss gradient, before any filter, projection or weight decay, so they are comparable across methods. \Cref{fig:gradients} compares the baseline, AdamW, WD, Grokfast-EMA and \pngwd{} on the four tasks, and \Cref{tab:gradturn} (Appendix~\ref{app:gini}) summarizes the Gini coefficient of each run up to the step at which it reaches the threshold.

\subsubsection{Memorization and generalization}
On ModMul and sparse parity, all methods follow the same pattern. During memorization the Gini coefficient, the top-10\% share and the CV fall, and they stay low while the validation accuracy is at chance. Generalization coincides with a sharp rise of all three measures. The length of the low plateau is the delay: the ModMul baseline stays near a Gini of 0.56 for about 30,000 steps and rises only when it groks, while \pngwd{} leaves the plateau about 250 steps after $s_1$. Across the four tasks, in all 85 runs of these four methods that reach the threshold, the Gini coefficient at the threshold step exceeds its minimum before that step by more than 0.01 (\Cref{tab:gradturn}). On a given task, the level reached at the threshold is similar across methods (0.75 to 0.82 on ModMul except AdamW, WD, and 0.86 to 0.87 on parity). This points to a property of the generalizing solution, not of the method that reaches it. \pngwd{} does not change this distribution; it only reaches it earlier.

\subsubsection{Enlarged initialization}
On MNIST, AdamW, WD and Grokfast-EMA show a large transient concentration between about 1,000 and 5,000 steps (median Gini up to about 0.92 and top-10\% share up to about 0.90), after they cross the threshold. \pngwd{} stays at about 0.85 and 0.72. On QM9, \pngwd{} keeps all three measures below those of the other methods for most of training and reaches the threshold at a lower Gini (0.941 against 0.986 for Grokfast-EMA). On MNIST, AdamW, WD and Grokfast-EMA shrink the large initial norm with a strong constant decay (2.0), and during this period most of the gradient falls on a small share of the weights. \pngwd{} shrinks the norm with the gate instead, and its gradient stays more evenly spread; this suggests that the concentration comes from the way the norm is reduced rather than from the norm itself.

\subsubsection{Inequality as a predictor of generalization}
If the minimum of the Gini coefficient announced generalization, its step would predict the threshold step. Over all runs of a task, however, the rank correlation between the two is weak and not significant on ModMul, MNIST and QM9, and negative on parity. The rise of the inequality happens together with generalization, not before it. This is why \pngwd{} switches phases on the training accuracy rather than on a gradient statistic. Other early signals, such as oscillations of the training loss, have been proposed to predict grokking \citep{notsawo2023predicting}; the gradient inequality we measure does not play this role.

% =============================================================================================
\section{Discussion and Limitations}\label{sec:discussion}
% =============================================================================================
\subsection{\pngwd{} versus specialized methods}
When the factor that delays generalization is known, a specialized method can be faster: constrained norm or simply a standard initialization on MNIST and QM9, and $\perp$Grad on sparse parity. Choosing the method per task, however, assumes this factor is known before training, which is rarely the case outside of benchmarks built to show grokking. A wrong choice is expensive: constrained norm, the fastest method on MNIST and QM9, is 25 times slower than \pngwd{} on ModMul and never reaches the threshold on parity. $\perp$Grad, the fastest on parity, never reaches it on MNIST or QM9 (\Cref{tab:summary}). Running several methods and keeping the best one multiplies the cost of training.

\pngwd{} avoids this choice: its gate turns on only when there is an excess norm, and its phases act only after memorization. It reaches the threshold on every seed of every task with settings that differ between tasks only in the weight decay schedule. Where a specialized method is faster, the gap is a constant factor (2.5 to 14 times in median steps), while a wrong specialized method fails completely. A specialized method remains preferable when the cause of the delay is known in advance; otherwise \pngwd{} is a safer default.

\subsection{Limitations}
The Comprehension decay still has to be set per task, and a weak task decay limits the final accuracy when the gate is off (MNIST with a standard initialization). The automatic rule of \Cref{sec:autowd} makes this choice less critical, but it was tested on two tasks only. The end value of the ModMul decay was also tuned by hand, while most baselines use their published settings. With a strong decay, long training after grokking needs the Stabilization phase, since otherwise the decay keeps shrinking the weights until the solution is lost (ModMul). A specialized method can be faster when the cause of the delay is known, for example $\perp$Grad on sparse parity, and our benchmarks are small, as is usual in grokking studies. Finally, Critical Windows and CvAdamW are our own implementations of the published descriptions.

% =============================================================================================
\section{Conclusion}\label{sec:conclusion}
% =============================================================================================
We introduced Phased Norm-Gated Weight Decay (\pngwd{}), a weight decay rule for faster grokking. It builds on the observation that, on the standard benchmarks, the delay is dominated either by the timing of weight decay (standard initialization) or by an excess initial norm (enlarged initialization). \pngwd{} handles both with three components: a memorization step detected online from the training accuracy or loss, a weight decay raised at this step, and a one-sided norm gate that removes an excess norm and switches itself off when there is none. Two optional extensions set the decay from the training loss and keep long training stable.

Against eleven baselines on four tasks, with 5 to 10 seeds, one evaluation grid and censoring-aware statistics, \pngwd{} reaches the threshold on every seed. It is the fastest method on modular multiplication, about twice as fast as Grokfast-EMA, and is among the three fastest methods on every task. Every method that is faster on one task fails or becomes much slower on another: constrained norm on modular multiplication and parity, and $\perp$Grad on MNIST and QM9.

The ablations show that the phases are needed on modular multiplication and sparse parity, that the gate is needed on MNIST and QM9, and that an online memorization step works better than a fixed one. One gate setting handles twofold to eightfold excess norms, and the automatic decay rule works from start values spread over a factor of 16. With a strong decay and long training, lowering the learning rate after generalization keeps the solution. For every method we analyze, the gradient concentrates on a few weights only when the model generalizes, so this concentration marks generalization but does not predict it.

Our benchmarks are small, as is usual in grokking studies, and the Comprehension decay still needs a per-task choice unless the automatic rule is used. Future work includes testing this rule on more tasks and after generalization, deciding from the run when to start the Stabilization phase, combining the phases with an adaptive decay strength such as that of CvAdamW, and applying \pngwd{} to larger models and datasets.

\section*{CRediT Authorship Contribution Statement}
\textbf{Hoang-Thang Ta}: Conceptualization, Methodology, Software, Validation, Formal analysis, Investigation, Writing -- Original Draft, Writing -- Review \& Editing, Visualization.

\section*{Declaration of Competing Interest}
The author declares that he has no known competing financial interests or personal relationships that could have appeared to influence the work reported in this paper.

\section*{Acknowledgements}
This research was supported by the VNUHCM-University of Information Technology's Scientific Research Support Fund.

%\section*{Data Availability}
%The benchmark datasets are publicly available. The code, the configuration of every run and the scripts that produce all tables and figures are available at \url{https://github.com/hoangthangta/PNG-WD-Grokking}.

\section*{Compliance with Ethical Standards}
This article does not contain any studies with human participants or animals performed by the author.

\section*{Declaration of Generative AI and AI-assisted Technologies in the Manuscript Preparation Process}
During the preparation of this work, the author used Claude (Anthropic) in order to edit the manuscript text and to help prepare the plotting scripts and the code documentation. After using this tool, the author reviewed and edited the content as needed and takes full responsibility for the content of the published article.

\bibliographystyle{elsarticle-harv}
\bibliography{elsarticle-template-num-names}

\newpage
\appendix
\renewcommand\thesubsection{\Alph{section}.\arabic{subsection}}

% =============================================================================================
\section{Baselines}\label{app:baselines}
% =============================================================================================
This appendix compares the baselines with \pngwd{} and lists their settings.

\subsection{Comparison of methods}
\Cref{tab:related} places \pngwd{} among the baselines. Only CvAdamW and \pngwd{} change the regularization at a training event, and only \pngwd{} also acts on the weight norm and decides from the run itself which of its parts to use.

\begin{table*}[!tp]
\caption{Comparison of grokking acceleration methods. Timing: the regularization changes at a training event or step. Norm: the method acts on an excess weight norm. Adaptive switch: the method decides from the training run itself which of its components to apply. State: extra memory per weight.}
\label{tab:related}
\centering
\small
\begin{adjustbox}{max width=\linewidth}
\begin{tabular}{lcccl}
\toprule
\textbf{Method} & \textbf{Timing} & \textbf{Norm} & \textbf{Adaptive switch} & \textbf{State} \\
\midrule
Grokfast-MA / EMA \citep{lee2024grokfast} & no & no & no & window / 1 buffer \\
Constrained norm \citep{liu2023omnigrok} & no & yes (norm fixed to $\rho$) & no & none \\
$\perp$Grad \citep{prieto2025grokking} & no & no & no & none \\
CPR \citep{franke2024cpr} & warm start & yes (bound) & no & per matrix scalars \\
CvAdamW \citep{pandev2026cvadamw} & memorization gate & no & no & scalars \\
Critical Windows \citep{ali2026critical} & fixed window & no & no & none \\
\pngwd{} (ours) & memorization step & yes (one-sided gate) & yes & none \\
\bottomrule
\end{tabular}
\end{adjustbox}
\end{table*}

\subsection{Hyperparameters}\label{app:hparams}
\Cref{tab:hparams} lists the settings of every method. All methods of a task share the model, the base optimizer, the learning rate, the batch size, the budget, the evaluation grid and the seeds, so that only the regularization rule differs. The baseline and Grokfast settings are those of the Grokfast scripts. For the other methods we use the values recommended in their papers, with four changes needed to run them under the same protocol. First, CvAdamW uses the learning rate of each task ($10^{-3}$) instead of its published $3 \times 10^{-4}$. On the MLP and graph models, which have no attention, it uses the variance of the output logits instead of the attention logits. Second, on QM9 the kappa form of CvAdamW diverges on the raw regression target, so its weight decay is capped at 1.0. Third, for Critical Windows we run six placements inside the 50,000-step budget (starts and lengths listed in the released configuration) in addition to the published window $[0.1T, 0.6T]$, and report the best placement per task. This gives the method a small advantage, since the best window is chosen on the same seeds. Fourth, the memorization gate of CvAdamW uses the running batch accuracy (training loss on QM9) instead of the per-epoch training accuracy, and stays open once opened, because our runs are counted in steps rather than epochs. The \pngwd{} settings are in \Cref{tab:png_settings}.

\begin{table*}[!tp]
\caption{Settings of each method per task. WD: weight decay. MA: window 100. EMA: $\alpha$ and amplification $\lambda$ of Grokfast. CW: Critical Windows placements (start, length) in steps; the best placement is reported.}
\label{tab:hparams}
\centering
\small
\begin{adjustbox}{max width=\linewidth}
\begin{tabular}{>{\raggedright\arraybackslash}p{2.8cm}>{\raggedright\arraybackslash}p{2.9cm}>{\raggedright\arraybackslash}p{2.9cm}>{\raggedright\arraybackslash}p{2.9cm}>{\raggedright\arraybackslash}p{2.9cm}}
\toprule
\textbf{Method} & \textbf{ModMul} & \textbf{MNIST} & \textbf{QM9} & \textbf{Parity} \\
\midrule
Base optimizer & Adam, lr $10^{-3}$, $\beta_2$ 0.98, batch 512 & AdamW, lr $10^{-3}$, batch 200 & AdamW, lr $10^{-3}$, batch 32 & AdamW, lr $10^{-3}$, $\beta_2$ 0.98, full batch \\
Baseline & WD 0 & WD 0.01 & WD 0 & WD 0 \\
AdamW, WD & AdamW, WD 1.0 & WD 2.0 & WD 0.01 & WD 1.0 \\
Grokfast-MA & $\lambda$ 5.0, WD 0.01 & $\lambda$ 0.1, WD 2.0 & $\lambda$ 1.0, WD 0.01 & $\lambda$ 5.0, WD 0.1 \\
Grokfast-EMA & $\alpha$ 0.98, $\lambda$ 2.0, WD 0.005 & $\alpha$ 0.8, $\lambda$ 0.1, WD 2.0 & $\alpha$ 0.9, $\lambda$ 1.0, WD 0.01 & $\alpha$ 0.98, $\lambda$ 2.0, WD 0.1 \\
$\perp$Grad & WD 0 & WD 0 & WD 0 & WD 0 \\
CvAdamW & AdamW, WD 0.1 & AdamW, WD 0.1 & AdamW, WD 0.1, kappa capped at 1.0 & AdamW, WD 0.1 \\
Critical Windows & best: (100, 2,000) & best: (1,000, 10,000) & best: $[0.1T, 0.6T]$ & best: $[0.1T, 0.6T]$ \\
Constrained norm & norm fixed to $\rho$, WD 0 & norm fixed to $\rho$, WD 0.01 & norm fixed to $\rho$, WD 0 & norm fixed to $\rho$, WD 0 \\
CPR (Kappa-WS) & Kappa-WS, warm start 1,000 & same & same & same \\
CPR (standard-init bound) & bound set to the standard-initialization norm & same & same & same \\
\bottomrule
\end{tabular}
\end{adjustbox}
\end{table*}

% =============================================================================================
\section{Properties of the Norm Gate}\label{app:theory}
% =============================================================================================
We analyze the gate of \Cref{eq:gate} with $c = 1$. Let $r_s = \|\theta_s\| / \rho$ be the norm ratio, $\eta$ the learning rate and $p \ge 1$.

\subsection{Gate alone}
Without the optimizer update, the gate gives $r_{s+1} = r_s \big(1 - \eta\,\lnorm\,(r_s - 1)^p\big)$ for $r_s > 1$.

\begin{proposition}\label{prop:gate}
If $r_0 > 1$ and $\eta\,\lnorm\,r_0 (r_0 - 1)^{p-1} \le 1$, then $r_s$ decreases monotonically, never falls below 1, and converges to 1.
\end{proposition}

\begin{proof}
Since $r_0 (r_0 - 1)^{p-1} > (r_0 - 1)^p$, the condition gives $\eta\,\lnorm\,(r_0 - 1)^p < 1$, so the factor $1 - \eta\,\lnorm\,(r_s - 1)^p$ lies in $(0, 1)$ while $1 < r_s \le r_0$, and $r_s$ decreases. Moreover,
\begin{equation*}
\begin{aligned}
r_{s+1} - 1 &= (r_s - 1)\big(1 - \eta\,\lnorm\,r_s (r_s - 1)^{p-1}\big)\\
&\ge (r_s - 1)\big(1 - \eta\,\lnorm\,r_0 (r_0 - 1)^{p-1}\big) \ge 0,
\end{aligned}
\end{equation*}
because $r \mapsto r (r - 1)^{p-1}$ is increasing for $r \ge 1$ and $r_s \le r_0$. By induction, $1 \le r_{s+1} \le r_s$. A monotone bounded sequence converges, and the only fixed point with $r \ge 1$ is $r = 1$.
\end{proof}

When the condition is violated, the factor can become negative and is clipped at 0, so a single step sets the weights to zero; this is the overshoot discussed in \Cref{sec:gate}.

\subsection{Rate}
In continuous time, $\dot r = -\eta\,\lnorm\,r (r - 1)^p$, and since $r \ge 1$ the excess $x = r - 1$ decays at least as fast as under $\dot x = -\eta\,\lnorm\,x^p$. For $p = 1$ the decay is exponential with time constant at most $1/(\eta\,\lnorm)$. For $p = 2$, $x_s \le x_0 / (1 + \eta\,\lnorm\,x_0\,s)$: the gate is strong while the excess is large and weak near $r = 1$, so it does not pin the norm at $\rho$. With $\eta = 10^{-3}$, $\lnorm = 8$ and $r_0 = 8$, the first step removes 39\% of the norm, and the ratio reaches 2 after 34 steps.

\subsection{Gate with training}
We write the optimizer step as $\theta_{s+1} = \theta_s - \eta\, u_s$. Let $a_s = \langle u_s, \theta_s \rangle / \|\theta_s\|$ be the component of $u_s$ along $\theta_s$ (its radial part): $a_s > 0$ shrinks the norm, and $a_s < 0$ increases it. To first order in $\eta$,
\begin{equation*}
\|\theta_{s+1}\| - \|\theta_s\| \approx -\eta\,\big(\lnorm\,(r_s - 1)^p\,\|\theta_s\| + a_s\big).
\end{equation*}

\begin{proposition}\label{prop:equilibrium}
If the radial update is constant with $a < 0$, the norm settles where the two terms cancel, at $r^\ast - 1 = \big(|a| / (\lnorm\,\rho\,r^\ast)\big)^{1/p}$.
\end{proposition}

The gate therefore leaves an excess that grows with the radial push of the gradient and shrinks with $\lnorm$, so the network can still increase its norm when the loss requires it. Constrained-norm training is the limit $\lnorm \to \infty$, where $r$ is held at 1 and no radial update is possible.

\subsection{Prediction of the sensitivity results}
\Cref{tab:gate_condition} evaluates the condition of \Cref{prop:gate} for the MNIST setting ($\eta = 10^{-3}$, $r_0 = 8$). It holds for every gate strength with $p = 1$ and $p = 2$, but only for $\lnorm = 2$ with $p = 3$. This matches \Cref{tab:sens_gate}: with $p = 3$, only $\lnorm = 2$ is fast, and every stronger gate is more than twice as slow and ends about one point lower in accuracy. The default $\lnorm = 8$, $p = 2$ satisfies the condition with a margin of about two.

\begin{table}[!tbp]
\caption{Value of $\eta\,\lnorm\,r_0 (r_0 - 1)^{p-1}$ for the MNIST setting ($\eta = 10^{-3}$, $r_0 = 8$). Values above 1 (bold) violate the condition of \Cref{prop:gate}.}
\label{tab:gate_condition}
\centering
\small
\begin{adjustbox}{max width=\linewidth}
\begin{tabular}{lrrrr}
\toprule
 & \textbf{$\lnorm = 2$} & \textbf{$\lnorm = 4$} & \textbf{$\lnorm = 8$} & \textbf{$\lnorm = 16$} \\
\midrule
$p = 1$ & 0.016 & 0.032 & 0.064 & 0.128 \\
$p = 2$ & 0.11 & 0.22 & 0.45 & 0.90 \\
$p = 3$ & 0.78 & \textbf{1.57} & \textbf{3.14} & \textbf{6.27} \\
\bottomrule
\end{tabular}
\end{adjustbox}
\end{table}

The analysis covers the gate only; we do not claim a convergence or generalization bound for the full training dynamics.

% =============================================================================================
\section{Sparse Parity at a 90\% Threshold}\label{app:parity90}
% =============================================================================================
On sparse parity, most methods end between 95\% and 97\% validation accuracy, so a 95\% threshold sits close to the ceiling. \Cref{tab:parity90} repeats the comparison with a 90\% threshold: the ranking is unchanged, and \pngwd{} and AdamW, WD remain close ($p = 0.47$).

\begin{table}[!tbp]
\caption{Sparse parity: steps to 90\% validation accuracy (10 seeds). p: Mann-Whitney U against Grokfast-EMA. $\uparrow$/$\downarrow$: higher/lower is better.}
\label{tab:parity90}
\centering
\footnotesize
\setlength{\tabcolsep}{4pt}
\begin{adjustbox}{max width=\linewidth}
\begin{tabular}{lrrrr}
\toprule
\textbf{Method} & \textbf{Grokked $\uparrow$} & \textbf{Steps (mean $\pm$ std) $\downarrow$} & \textbf{Median $\downarrow$} & \textbf{p} \\
\midrule
Baseline & 0/10 & $>$50,000 & $>$50k & $<$0.001 \\
AdamW, WD & 10/10 & $5{,}312 \pm 1{,}429$ & 5,250 & $<$0.001 \\
Grokfast-MA & 10/10 & $11{,}573 \pm 4{,}863$ & 13,150 & $<$0.001 \\
Grokfast-EMA & 10/10 & $31{,}100 \pm 8{,}844$ & 32,300 & -- \\
$\perp$Grad & 10/10 & $\mathbf{631 \pm 77}$ & \textbf{605} & $<$0.001 \\
CvAdamW (kappa) & 10/10 & $11{,}100 \pm 3{,}162$ & 9,850 & $<$0.001 \\
CvAdamW (z-score) & 10/10 & $30{,}640 \pm 8{,}491$ & 28,100 & 0.734 \\
Critical Windows (best) & 10/10 & $6{,}248 \pm 2{,}088$ & 6,100 & $<$0.001 \\
Constrained norm & 0/10 & $>$50,000 & $>$50k & $<$0.001 \\
CPR (Kappa-WS) & 6/10 & $41{,}450 \pm 4{,}888$ & 46,300 & 0.002 \\
CPR (standard-init bound) & 0/10 & $>$50,000 & $>$50k & $<$0.001 \\
\pngwd{} (ours) & 10/10 & $6{,}495 \pm 3{,}402$ & 5,700 & $<$0.001 \\
\bottomrule
\end{tabular}
\end{adjustbox}
\end{table}

% =============================================================================================
\section{Further Ablation and Sensitivity Results}\label{app:ablation}
% =============================================================================================
This appendix gives the further ablations and the full results behind \Cref{sec:phase3,sec:sensitivity}.

\subsection{Further ablations}
\Cref{tab:ablation_extra} gives the variants of the memorization detector and of the gate that are not in \Cref{tab:ablation}. Forbidding $s_1$ before step 500 slows ModMul by 35\% and has no significant effect on parity, where memorization happens within about 93 steps. Taking $\rho$ as the norm at $s_1$ is equivalent to removing the gate on MNIST, because by then the excess norm is part of the reference. Taking $\rho$ from a freshly initialized copy, applying the gate through the optimizer weight decay instead of a direct shrinkage, or using Adam instead of AdamW gives the same results as \pngwd{}.

\begin{table}[!tbp]
\caption{Further ablations of \pngwd{}. Cells as in \Cref{tab:ablation}, with the p-value of the Mann-Whitney U test against \pngwd{}.}
\label{tab:ablation_extra}
\centering
\footnotesize
\setlength{\tabcolsep}{3pt}
\begin{adjustbox}{max width=\linewidth}
\begin{tabular}{lll}
\toprule
\textbf{Variant} & \textbf{Task} & \textbf{Result} \\
\midrule
$s_1$ not before step 500 & ModMul & 5/5, +35\%, $p = 0.012$ \\
 & Parity & 10/10, $-18\%$, $p = 0.33$ \\
$\rho$ from a fresh default init & MNIST & 5/5, $-2\%$, 91.32\%, $p = 0.92$ \\
$\rho$ = norm at $s_1$ & MNIST & 5/5, +9,803\%, 85.39\%, $p = 0.012$ \\
Gate term added to optimizer WD & MNIST & 5/5, $0\%$, 91.32\%, $p = 1.0$ \\
Adam instead of AdamW & MNIST & 5/5, $0\%$, 91.34\%, $p = 1.0$ \\
\bottomrule
\end{tabular}
\end{adjustbox}
\end{table}

\subsection{Third phase on MNIST and QM9}
\Cref{tab:phase3} supports \Cref{sec:phase3}. On MNIST, only the learning-rate drop changes the final accuracy significantly (2.2 points lower). On QM9, no variant changes the mean minimum loss significantly, but all variants lower its spread, which comes from the two slow seeds.

\begin{table}[!tbp]
\caption{Third phase after $s_2$ on MNIST (final validation accuracy, 5 seeds) and QM9 (minimum validation loss, 10 seeds). p: Mann-Whitney U against two-phase \pngwd{}. $\uparrow$/$\downarrow$: higher/lower is better.}
\label{tab:phase3}
\centering
\footnotesize
\setlength{\tabcolsep}{4pt}
\begin{adjustbox}{max width=\linewidth}
\begin{tabular}{lrrrr}
\toprule
 & \multicolumn{2}{c}{\textbf{MNIST}} & \multicolumn{2}{c}{\textbf{QM9}} \\
\cmidrule(lr){2-3}\cmidrule(lr){4-5}
\textbf{Variant} & \textbf{Final val acc (\%) $\uparrow$} & \textbf{p} & \textbf{Min val loss $\downarrow$} & \textbf{p} \\
\midrule
\pngwd{} (two phases) & $91.24 \pm 0.10$ & -- & $0.488 \pm 0.203$ & -- \\
+ phase 3: LR $\times 0.1$ & $89.05 \pm 0.78$ & 0.008 & $0.524 \pm 0.132$ & 0.39 \\
+ phase 3: WD $\times 0$ & $91.42 \pm 0.42$ & 0.69 & $0.450 \pm 0.079$ & 0.73 \\
+ phase 3: WD $\times 0.1$ & $91.33 \pm 0.26$ & 1.00 & $0.480 \pm 0.167$ & 0.91 \\
+ phase 3: WD $\times 0.5$ & $91.36 \pm 0.19$ & 0.22 & $0.490 \pm 0.187$ & 0.79 \\
+ phase 3: WD $\times 5$ & $91.25 \pm 0.09$ & 1.00 & $0.421 \pm 0.102$ & 0.68 \\
+ phase 3: WD $\times 10$ & $91.23 \pm 0.14$ & 1.00 & $0.478 \pm 0.130$ & 0.79 \\
\bottomrule
\end{tabular}
\end{adjustbox}
\end{table}

\subsection{Gate settings on MNIST}
\Cref{tab:sens_gate} gives the full grid behind \Cref{sec:sensitivity}. The grid shows three patterns. With $p = 2$, every gate strength from 2 to 16 reaches the threshold within about 1.5 times the default steps, which no other power does. With $p = 3$, a strong gate overshoots: in its first steps it shrinks the norm far below $\rho$, and the model ends about one point lower. Raising $c$ above 1 lets the norm settle slightly above $\rho$, which costs a few steps and gains a few tenths of a point of accuracy.

\begin{table}[!tbp]
\caption{Sensitivity of the norm gate on MNIST: steps to 84.40\% validation accuracy (95\% of the final accuracy of the baseline) and final validation accuracy (mean $\pm$ std, 5 seeds, all seeds reach the threshold). Default marked with *. Bold: gate settings within the default's speed ($p > 0.05$ on steps) and with at least its accuracy. $\uparrow$/$\downarrow$: higher/lower is better.}
\label{tab:sens_gate}
\centering
\footnotesize
\setlength{\tabcolsep}{4pt}
\begin{adjustbox}{max width=\linewidth}
\begin{tabular}{lrrr}
\toprule
\textbf{Setting} & \textbf{Steps $\downarrow$} & \textbf{Final val acc (\%) $\uparrow$} & \textbf{Change in steps $\downarrow$} \\
\midrule
$\lnorm = 2$, $p = 1$ & $1{,}104 \pm 268$ & $91.36 \pm 0.18$ & +138\% \\
$\lnorm = 2$, $p = 2$ & $718 \pm 170$ & $91.58 \pm 0.21$ & +55\% \\
$\lnorm = 2$, $p = 3$ & $\mathbf{450 \pm 107}$ & $\mathbf{91.44 \pm 0.17}$ & $-3\%$ \\
$\lnorm = 4$, $p = 1$ & $972 \pm 272$ & $91.14 \pm 0.21$ & +109\% \\
$\lnorm = 4$, $p = 2$ & $\mathbf{564 \pm 151}$ & $\mathbf{91.52 \pm 0.12}$ & +22\% \\
$\lnorm = 4$, $p = 3$ & $1{,}546 \pm 975$ & $90.23 \pm 0.35$ & +233\% \\
$\lnorm = 8$, $p = 1$ & $944 \pm 428$ & $90.81 \pm 0.22$ & +103\% \\
$\lnorm = 8$, $p = 2$* & $464 \pm 104$ & $91.24 \pm 0.10$ & -- \\
$\lnorm = 8$, $p = 3$ & $1{,}178 \pm 500$ & $89.93 \pm 0.21$ & +154\% \\
$\lnorm = 16$, $p = 1$ & $724 \pm 216$ & $90.96 \pm 0.17$ & +56\% \\
$\lnorm = 16$, $p = 2$ & $458 \pm 151$ & $91.09 \pm 0.16$ & $-1\%$ \\
$\lnorm = 16$, $p = 3$ & $1{,}078 \pm 377$ & $89.93 \pm 0.19$ & +132\% \\
\midrule
$c = 0.8$ & $452 \pm 134$ & $91.05 \pm 0.18$ & $-3\%$ \\
$c = 1.2$ & $\mathbf{504 \pm 138}$ & $\mathbf{91.62 \pm 0.16}$ & +9\% \\
$c = 1.5$ & $\mathbf{606 \pm 115}$ & $\mathbf{91.83 \pm 0.45}$ & +31\% \\
\midrule
Comprehension WD $\times 0.25$ & $464 \pm 104$ & $91.38 \pm 0.19$ & 0\% \\
Comprehension WD $\times 4$ & $464 \pm 104$ & $91.27 \pm 0.12$ & 0\% \\
\bottomrule
\end{tabular}
\end{adjustbox}
\end{table}

% =============================================================================================
\section{Training Dynamics and Gradient Inequality}\label{app:dynamics}
\begin{figure*}[!tp]
  \centering
  \includegraphics[width=\linewidth]{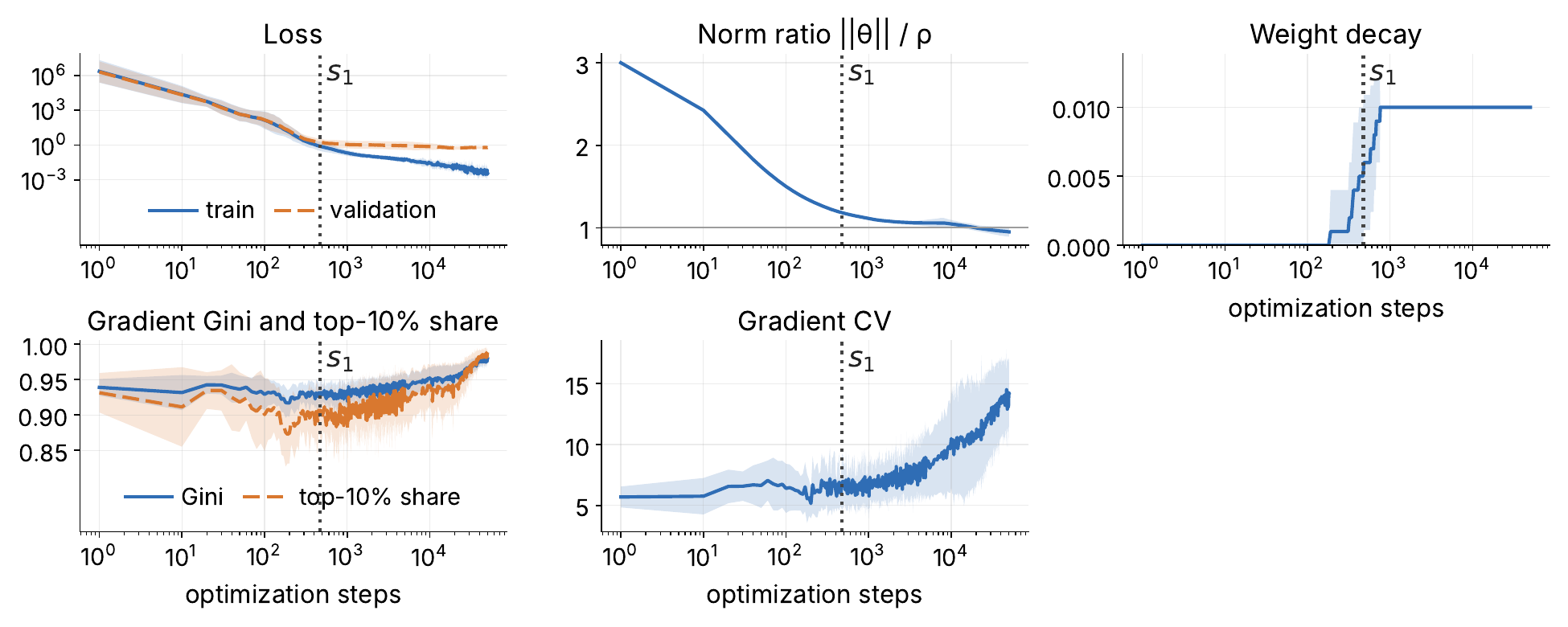}
  \caption{Training dynamics of \pngwd{} on QM9 (mean $\pm$ std over 10 seeds). The norm ratio starts at 3 and is brought close to 1 by the gate.}
  \label{fig:dyn_qm9}
\end{figure*}

\begin{figure*}[!tp]
  \centering
  \includegraphics[width=\linewidth]{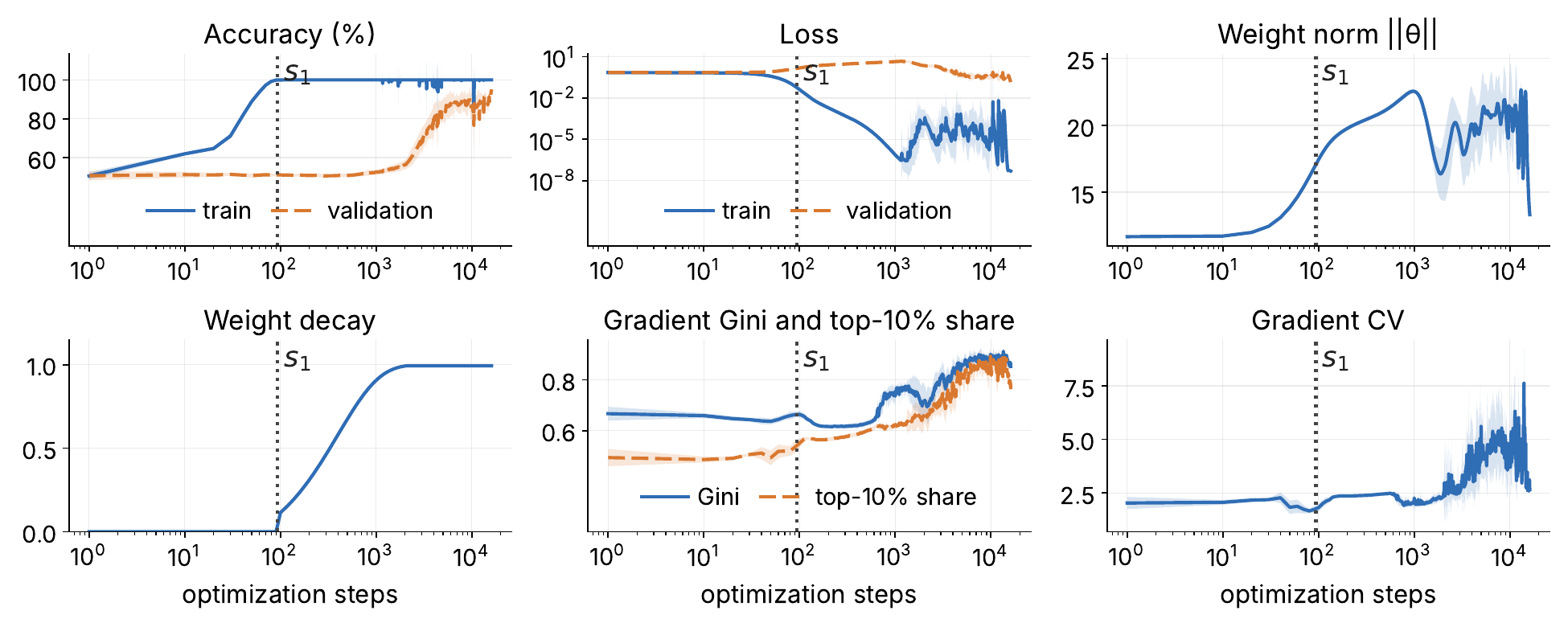}
  \caption{Training dynamics of \pngwd{} on sparse parity (mean $\pm$ std over 10 seeds). Memorization happens at about step 93; the weight decay then rises from 0.1 to 1.0 over 2,000 steps and the validation accuracy rises after several thousand steps. The gate is off, so the third panel shows the weight norm.}
  \label{fig:dyn_parity}
\end{figure*}

% =============================================================================================
\Cref{fig:dyn_qm9,fig:dyn_parity} complete \Cref{sec:dynamics} with the two remaining tasks, and Appendix~\ref{app:gini} gives the numbers behind \Cref{sec:gradients}.

\subsection{QM9}
The task is a regression, so the figure has no accuracy panel. The initialization is three times larger than standard. The gate brings the norm ratio from 3 to about 1.2 by the memorization step (median $s_1$ of about 440 steps) and close to 1 after a few thousand steps. The weight decay switches from 0 to 0.01 at $s_1$; the staircase in the panel is the average of runs whose $s_1$ differs. The validation loss stops following the training loss soon after $s_1$ and then decreases slowly, while the training loss keeps falling. The gradient becomes more concentrated over the whole run, with the largest increase after about $10^4$ steps, when the model fits the training set more closely than the validation set.

\subsection{Sparse parity}
The model memorizes the training set within about 93 steps, while the validation accuracy stays at 50\%. During memorization the weight norm grows from about 12 to about 17, and it keeps growing to about 22 during the first 1,000 steps after $s_1$ while the weight decay rises from 0.1 to 1.0. The norm then drops to about 17, and the validation accuracy rises between about 2,000 and 5,000 steps. The training loss becomes noisy in the same period, as the decay pulls the model away from the memorizing solution. The gradient Gini coefficient and top-10\% share rise in two steps, at about 700 steps and between 3,000 and 10,000 steps, the second coinciding with generalization, as in \Cref{sec:gradients}.

\subsection{Gini coefficient before generalization}\label{app:gini}
\Cref{tab:gradturn} gives the per-method numbers behind \Cref{sec:gradients}. The step of the Gini minimum is far from the threshold step for the slow methods (2,165 against 35,512 for the ModMul baseline), so it does not predict when generalization happens.

\begin{table*}[!tp]
\caption{Gini coefficient of the loss gradient before generalization (median over the seeds that reach the threshold; Gini smoothed with a running median over 5 evaluations). $t^*$: step at which the threshold is reached. Minimum: lowest Gini between step 1 and $t^*$, and the step at which it occurs. Rise: number of runs whose Gini at $t^*$ exceeds this minimum by more than 0.01. The baseline does not reach the threshold on QM9 and parity.}
\label{tab:gradturn}
\centering
\small
\begin{adjustbox}{max width=\linewidth}
\begin{tabular}{llrrrrrr}
\toprule
\textbf{Task} & \textbf{Method} & \textbf{$t^*$} & \textbf{Gini at start} & \textbf{Minimum} & \textbf{Step of minimum} & \textbf{Gini at $t^*$} & \textbf{Rise} \\
\midrule
ModMul & Baseline & 35,512 & 0.709 & 0.538 & 2,165 & 0.824 & 4/4 \\
 & AdamW, WD & 1,000 & 0.699 & 0.586 & 160 & 0.627 & 5/5 \\
 & Grokfast-EMA & 1,100 & 0.699 & 0.697 & 210 & 0.814 & 5/5 \\
 & \pngwd{} & 540 & 0.699 & 0.560 & 240 & 0.746 & 5/5 \\
\midrule
MNIST & Baseline & 46,250 & 0.790 & 0.751 & 60 & 0.879 & 5/5 \\
 & AdamW, WD & 1,480 & 0.790 & 0.746 & 130 & 0.858 & 5/5 \\
 & Grokfast-EMA & 1,390 & 0.790 & 0.750 & 130 & 0.855 & 5/5 \\
 & \pngwd{} & 410 & 0.790 & 0.784 & 160 & 0.807 & 5/5 \\
\midrule
QM9 & AdamW, WD & 36,750 & 0.939 & 0.920 & 865 & 0.980 & 2/2 \\
 & Grokfast-EMA & 26,750 & 0.934 & 0.934 & 1 & 0.986 & 7/7 \\
 & \pngwd{} & 740 & 0.939 & 0.906 & 205 & 0.941 & 10/10 \\
\midrule
Parity & AdamW, WD & 8,450 & 0.657 & 0.613 & 195 & 0.867 & 10/10 \\
 & Grokfast-EMA & 34,700 & 0.652 & 0.652 & 1 & 0.867 & 7/7 \\
 & \pngwd{} & 9,050 & 0.657 & 0.610 & 325 & 0.857 & 10/10 \\
\bottomrule
\end{tabular}
\end{adjustbox}
\end{table*}

% =============================================================================================
\section{Reproducibility}\label{app:repro}
% =============================================================================================
The code, the configuration of every run and the scripts that produce all tables and figures are released with the paper. The tables and figures can be recomputed from the saved runs with one command, without retraining. The data pipelines and models were checked against the Grokfast and $\perp$Grad reference implementations (dataset splits, labels, model sizes, initialization and the Grokfast filters). The only deviation is the ModMul learning-rate warm-up, which starts at $0.1\times$ the learning rate instead of 0, identical for all methods.

All runs were made on one NVIDIA RTX 3060 Ti (8 GB) with up to three runs in parallel. With three parallel runs, a \pngwd{} run took about 15 seconds on ModMul (it stops at the threshold), one to two minutes on sparse parity, about 5 minutes on QM9 and 3 to 10 minutes on MNIST (50,000 steps). The experiments reported in this paper comprise about 1,100 runs.

\end{document}